\documentclass[11pt,letterpaper]{article}

\usepackage[T1]{fontenc}
\usepackage{lmodern}
\usepackage[margin=1in]{geometry}
\usepackage[nopatch=footnote]{microtype}
\usepackage{graphicx}
\usepackage{etoolbox}
\makeatletter
\@ifundefined{Gread@transgrouptrue}{}{%
  \patchcmd{\Gread@pdf}{\Gread@transgrouptrue}{\Gread@transgroupfalse}{}{}%
}
\makeatother
\usepackage{amssymb}
\usepackage{booktabs}
\usepackage{multirow}
\usepackage{pifont}
\usepackage{xcolor}
\usepackage{tcolorbox}
\usepackage{placeins}

\usepackage{amsmath,amsfonts,bm}

\newcommand{\method}{Canvas-VLN}

\def\eqref#1{equation~\ref{#1}}

\def\1{\bm{1}}

\DeclareMathAlphabet{\mathsfit}{\encodingdefault}{\sfdefault}{m}{sl}
\SetMathAlphabet{\mathsfit}{bold}{\encodingdefault}{\sfdefault}{bx}{n}

\usepackage[authoryear,round]{natbib}
\setcitestyle{citesep={;},aysep={,},yysep={;}}
\usepackage[hidelinks]{hyperref}

\newcommand{\RtwoRSR}{53.83}

\newcommand{\RxrFullSR}{60.56}

\newcommand{\RxrReachN}{3,570}

\newcommand{\RtwoBudgetGain}{3.15}
\newcommand{\RxrBudgetGain}{5.63}

\newcommand{\papertitle}{Canvas-VLN: From Future Plans to Execution-Grounded Memories for Vision-Language Navigation}
\title{\papertitle}
\hypersetup{
  pdftitle={\papertitle},
  pdfauthor={Hansheng Liang, Junyuan Liang, Yakun Fang, Xinting Jiang, Xueli Jiang, Song Peng, Ruifang Zhai}
}

\author{%
  Hansheng Liang\textsuperscript{1}\quad
  Junyuan Liang\textsuperscript{2}\quad
  Yakun Fang\textsuperscript{1}\quad
  Xinting Jiang\textsuperscript{1}\\
  Xueli Jiang\textsuperscript{1}\quad
  Song Peng\textsuperscript{1}\quad
  Ruifang Zhai\textsuperscript{1}\\[3pt]
  {\small \textsuperscript{1}Huazhong Agricultural University\quad
  \textsuperscript{2}Fudan University}%
}
\date{}

\newcommand{\xmark}{\ding{55}}
\newcommand{\cmark}{\ensuremath{\checkmark}}

\tcbuselibrary{skins,breakable}

\newcommand{\promptslot}[1]{%
  \texttt{\textless#1\textgreater}%
}

\newtcolorbox{rolloutbox}{
    enhanced,
    breakable,
    width=\linewidth,
    colback=black!4,
    colframe=black!35,
    boxrule=0.4pt,
    arc=1.5mm,
    outer arc=1.5mm,
    boxsep=0pt,
    left=5pt,
    right=5pt,
    top=4pt,
    bottom=4pt,
    before skip=6pt,
    after skip=6pt,
    fontupper=\normalsize,
    before upper={
        \setlength{\parindent}{0pt}
        \setlength{\parskip}{0pt}
    }
}

\begin{document}

\maketitle

\begin{abstract}
Vision-and-Language Navigation (VLN) requires an agent to make long-horizon, closed-loop decisions in continuous environments by following natural-language instructions. Recent methods translate the outputs of vision-language models into executable local plans by predicting action chunks, image-space goal points, or pixel trajectories. However, existing trajectory-based approaches typically treat trajectories as disposable action outputs, while representing historical context using sequences of raw observations or textual action chunks. Consequently, future planning and past execution experience reside in different representation spaces. We present \method{}, a unified canvas–trajectory navigation framework in which pixel trajectories serve three roles: supervision targets, online plans, and navigation memory. The model predicts a future pixel trajectory on the current navigation canvas, and a local controller executes a short prefix of the predicted trajectory. The waypoints actually traversed by the agent are then reprojected onto historical anchor images to construct a Gated Execution-Trajectory Memory. This memory adaptively commits local trajectory segments according to visibility, waypoint budget, and turning events, while explicit turn states connect consecutive historical anchors. It thereby maintains a long-horizon, execution-grounded navigation context under a fixed visual-memory budget. \method{} thus establishes a predict–execute–write-back loop, in which a predicted future trajectory becomes historical trajectory evidence after execution and subsequently informs the next planning step. Trained solely on the official R2R-CE and RxR-CE navigation
demonstrations, without additional training data or DAgger augmentation,
\method{} achieves a Success Rate (SR) of \RtwoRSR\% on R2R-CE Val-Unseen
and \RxrFullSR\% on RxR-CE Val-Unseen, establishing a new state of the art
on RxR-CE among methods trained exclusively on task-specific navigation data.

Project page: \url{https://github.com/Haidarshow/Canvas-VLN}
\end{abstract}

\section{Introduction}

Vision-and-Language Navigation in Continuous Environments~\citep{r2r-vln,vln-ce} requires an embodied agent to translate a natural-language instruction into a sequence of closed-loop decisions under partial visual observability. Beyond grounding the next action in the current observation, the agent must continuously infer which parts of the instruction have already been completed and how its executed motion has changed the navigation state. This requirement becomes increasingly challenging over long trajectories, where local planning errors, camera rotations, and repeated observations make execution progress difficult to recover from visual history alone.

Recent VLM-based navigators have progressively shifted from predicting discrete actions or action chunks to planning directly in image space~\citep{navid,NaVILA}. Pixel-goal methods ground navigable waypoints in the current observation, establishing a spatial interface between visual reasoning and robot control~\citep{goal2pixel}, while pixel-trajectory methods further describe the local interaction process leading toward a waypoint. By representing motion as an ordered sequence of image coordinates, trajectory prediction provides richer geometric supervision and a more executable local plan than an isolated target point~\citep{trajvln}.

\begin{figure}[tbp]
    \centering
    \includegraphics[width=\linewidth]{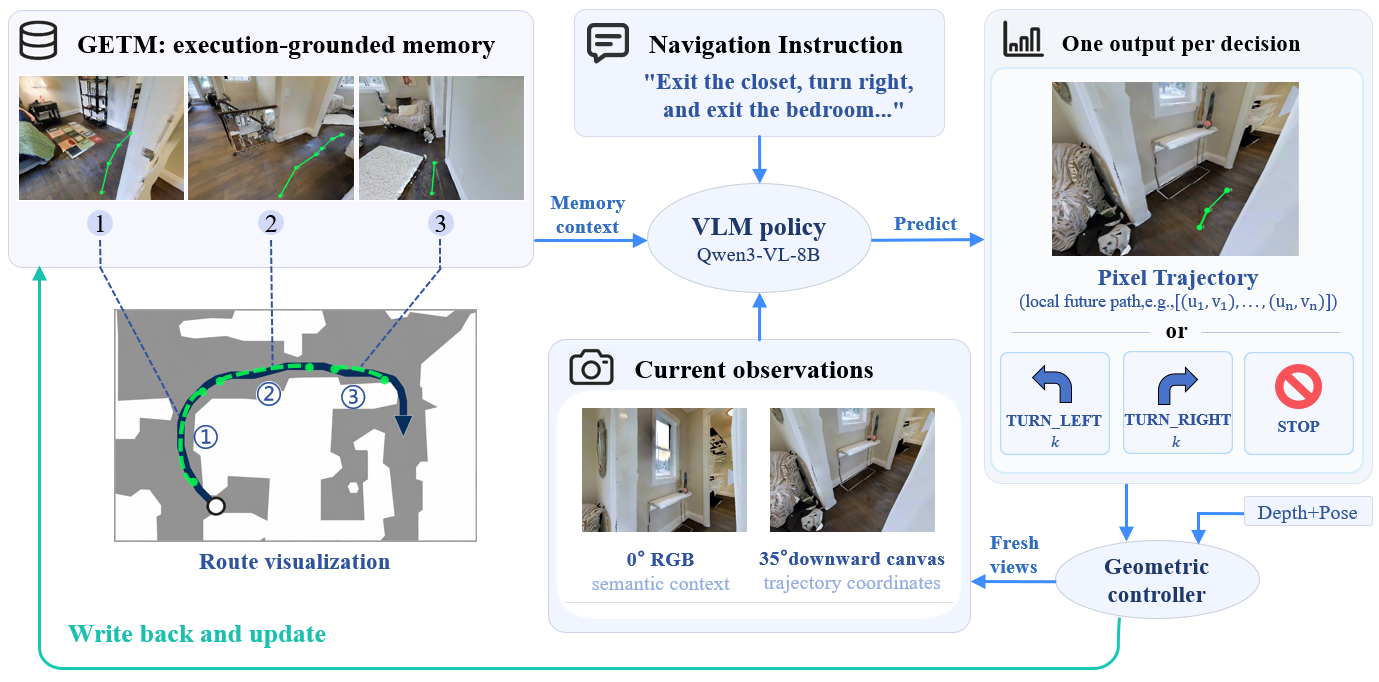}
    \caption{Canvas-VLN: Navigation with an evolving record of execution.}
    \label{fig:task-overview}
\end{figure}

Nevertheless, this progress has primarily changed how an agent represents its future motion. Historical context is still commonly represented using raw observations, selected keyframes, compressed visual tokens, or textual action records~\citep{streamvln,gavln}. These representations preserve what the agent has observed, but leave the motion actually executed in each observation implicit. As a result, a predicted trajectory is discarded after execution, and the model must reconstruct navigation progress from heterogeneous visual and action histories. We refer to this discrepancy as an open representation loop between future planning and past execution.

Our key insight is that a pixel trajectory need not be a disposable action output. It can instead serve as a shared visual language for both intended future motion and realized past experience. 

Based on this insight, we introduce \method{}, a unified canvas-trajectory framework that closes the loop between prediction, execution, and memory. At each decision step, the model receives two complementary current views: a horizontal RGB image that preserves distant landmarks and semantic context, and a \(35^\circ\) pitched-down trajectory canvas that provides a stable image coordinate frame for local motion. Conditioned on these views, the navigation instruction, and the execution history, the model generates exactly one of three output types: an ordered pixel trajectory for forward motion, \texttt{TURN\_LEFT}~$k$ or \texttt{TURN\_RIGHT}~$k$ for \(k\) consecutive \(15^\circ\) rotations, or STOP. The explicit grammar ensures that pixel coordinates always refer to the trajectory canvas and that non-translational actions remain unambiguous.

The central component of \method{} is Gated Execution-Trajectory Memory (GETM). Rather than writing a predicted plan directly into memory, the controller first executes only a short prefix of the plan. The positions actually reached by the agent are then reprojected into the coordinate frame of a historical anchor observation and rendered as an ordered trajectory overlay. Consequently, each memory image records not only what was visible at that location, but also how the agent actually moved away from it.

A single anchor cannot represent an arbitrarily long route because the executed path eventually leaves its visible region or undergoes a substantial change in orientation. GETM therefore maintains a local execution segment until a deterministic gating event is reached, including loss of visibility, exhaustion of the trajectory-point budget, or a sufficiently large accumulated turn. The segment is then committed and a new anchor is created. Natural-language yaw transitions connect consecutive anchors, while a compact short-horizon turn trace records recent rotations that have not yet resulted in visible translational motion. Under a fixed visual-memory budget, this design represents long navigation histories as a temporally ordered sequence of local trajectory coordinate frames.

\method{} thus forms a closed-loop predict–execute–write-back process. An expert future path first appears as a trajectory supervision target. During inference, the model converts the same form of trajectory into a local plan. After partial execution, the realized portion of that plan becomes historical trajectory evidence that informs the next decision. 

We train Canvas-VLN through supervised fine-tuning on the two most prominent VLN-CE~\citep{vln-ce}benchmarks: R2R-CE and RxR-CE~\citep{r2r-vln,rxr}, without synthetic navigation data, reinforcement learning, or DAgger~\citep{dagger}. The resulting model achieves an SR of \RtwoRSR\%  on R2R-CE val-unseen and \RxrFullSR\% on RxR-CE val-unseen. 

These results demonstrate that the proposed trajectory-centered interface supports robust navigation performance across both concise and long-form navigation instructions.

In summary, our contributions are threefold:

\begin{itemize}
    \item We formulate continuous VLN as a trajectory-centered closed-loop
    process in which translational motion shares a common canvas
    representation across expert supervision, online planning, and
    execution-grounded memory.

    \item We introduce GETM, which writes actually executed trajectories
    onto adaptively committed historical anchors and preserves cross-anchor
    orientation through explicit yaw transitions and short-horizon turn
    states under a fixed visual-memory budget.

    \item Comprehensive experiments on VLN-CE benchmarks demonstrate that \method{} achieves competitive short-horizon navigation performance and state-of-the-art long-horizon performance without additional training data. These results validate execution-grounded trajectory write-back as an effective memory principle for continuous VLN.
\end{itemize}

\section{Related work}
\subsection{Representing navigation history}
Vision-and-Language Navigation (VLN) requires an embodied agent to follow
natural-language instructions through multi-step interaction with partially
observable environments~\citep{r2r-vln,vln-ce}. Because each observation reveals
only a limited portion of the environment, representing navigation history is
crucial for retaining previously observed landmarks, tracking instruction
progress, and grounding current decisions in executed motion. Prior methods
encode history through recurrent cross-modal states, sequences of egocentric
frames, or explicit long-horizon visual encoders~\citep{vln-bert,hamt,navid}. Other approaches construct structured
scene or map memories~\citep{gridmm,mapnav,gavln,sedualvln}, while recent video-based policies
compress long histories through multi-timescale visual tokens, slow--fast
contexts, or separate visual-semantic and spatial-geometric memories~\citep{uni-navid,streamvln,janusvln}.

Most closely related to our history representation, Goal2Pixel overlays the
traversed path on selected historical keyframes, demonstrating that executed
motion provides useful context beyond raw visual appearance~\citep{goal2pixel}. In Goal2Pixel, however, past motion annotates retained
keyframes, whereas future planning is expressed as a single goal pixel.
Canvas-VLN instead organizes navigation history as bounded,
execution-grounded trajectory segments on historical visual anchors. It
thereby represents realized motion in the same pixel-trajectory form used for
local planning.

\subsection{Pixel-space planning in continuous environments}
Continuous VLN requires language-conditioned decisions to be converted into
physically executable motion~\citep{vln-ce}. Earlier methods directly predict
primitive actions or action chunks, or introduce learned waypoint interfaces
between high-level instruction following and low-level control~\citep{hpn+dn,hong2022bridging,navid,uni-navid}. Recent
approaches increasingly move this interface into the image plane through
image-grounded subgoal prediction~\citep{dualvln,goal2pixel}. Goal2Pixel, for
example, predicts a visible navigable pixel and recovers a three-dimensional
waypoint through camera geometry. However, an individual goal pixel conveys
limited information about the path leading to that destination.

Trajectory-level approaches instead represent future motion with multiple
ordered waypoints~\citep{beyondwaypoints,trajvln}. Most directly, Traj-VLN
autoregressively generates image-space trajectories rather than isolated pixel
goals, providing richer geometric supervision and local motion intent.
Canvas-VLN builds on this trajectory-based planning paradigm but extends pixel
trajectories beyond transient planning outputs: predicted trajectories guide
local execution, while the motion actually completed by the agent is written
back as historical trajectory evidence. This creates a trajectory-centered
predict--execute--write-back loop that connects future planning with past
execution.

\section{Method}
\label{sec:method}

\subsection{Task definition and method overview}
\label{sec:task definition and method overview}

Vision-and-language navigation in continuous environments (VLN-CE) requires
an embodied agent to follow a natural-language instruction $\mathcal{I}$ and reach an
unobserved goal using its onboard observations. At decision step $t$, a
typical VLN policy reasons over the current observation $O_t$ and a history of
past observations $O_{<t}$, and predicts a structured plan, an action chunk,
or one or more pixel-space navigation targets. 
A VLN policy must therefore jointly understand the instruction, current
visual context, and navigation history, and repeatedly predict the
next action until it reaches the target location. This perception--prediction--execution process is
repeated until the agent terminates the episode. An episode is successful
only when the agent explicitly stops within $3\,\mathrm{m}$ geodesic distance
of the goal.

Canvas-VLN operates at two temporal resolutions. The index \(t\) denotes
VLM decision steps, whereas \(\tau\) denotes low-level environment actions
executed between decisions \(t\) and \(t+1\). At each decision step, the VLM
receives the instruction, bounded GETM history, recent rotation trace, and
two current visual views. It predicts a pixel trajectory, a rotation command,
or termination. The controller executes the prediction, and only the motion
actually realized by the agent is written into GETM before the next decision.

\subsection{Gated execution-trajectory memory}
\label{sec:getm}

Gated Execution-Trajectory Memory (GETM) represents navigation history by
drawing the agent's actually executed trajectory on historical egocentric
observations. Unlike a predicted trajectory, which may be only partially executed
because of collisions or local-control deviations, the executed trajectory
records the motion actually realized by the agent.

At the beginning of an episode, the initial $35^\circ$ RGB-D observation
defines an active memory anchor $a$. The anchor stores its RGB image
$O_a^{35^\circ}$, depth map $D_a^{35^\circ}$, and world-to-camera transformation
$\mathbf{T}_{a\leftarrow \mathrm{w}}$. As the agent moves, its executed world positions are
sampled according to accumulated translation with an interval of
$\delta=0.5\,\mathrm{m}$. A sampled position $\mathbf{x}_\tau^{\mathrm{w}}$ is projected into the
active anchor as
\begin{equation}
    \begin{aligned}
        \mathbf{p}_\tau^a
        &=
        \pi\left(
            \mathbf{K}
            \begin{bmatrix}
                \mathbf{I}_3 & \mathbf{0}
            \end{bmatrix}
            \mathbf{T}_{a\leftarrow \mathrm{w}}
            \begin{bmatrix}
                \mathbf{x}_\tau^{\mathrm{w}} \\ 1
            \end{bmatrix}
        \right), 
        \quad
        H_a
        &=
        \operatorname{Draw}
        \left(
            O_a^{35^\circ},
            E_a
        \right),
    \end{aligned}
    \label{eq:getm_projection}
\end{equation}
where $K$ is the camera intrinsic matrix, $\pi(\cdot)$ denotes perspective
division, and $E_a=(\mathbf{p}_1^a,\ldots, \mathbf{p}_{\lvert E_a\rvert}^a)$ is the ordered sequence of
visible execution points. A point is visible if it has positive depth, lies
inside the valid image region, and agrees with the depth stored at the anchor.
Connecting these points produces the execution-trajectory image $H_a$, which
describes how the agent actually moved after observing $O_a^{35^\circ}$.

The active anchor is retained only while it can reliably represent subsequent
motion. Specifically, GETM applies the following deterministic gating rule:
\begin{equation}
    g_a =
    \begin{cases}
        \text{\textsc{Commit}}(\text{large-turn}),
        & \lvert\Delta\psi_a\rvert \geq \psi_{\max}, \\[2pt]
        \text{\textsc{Commit}}(\text{point-budget}),
        & \lvert E_a\rvert \geq N_p, \\[2pt]
        \text{\textsc{Commit}}(\text{out-of-view}),
        & V_a(\mathbf{x}_{\mathrm{new}}^{\mathrm{w}})=0, \\[2pt]
        \text{\textsc{Keep}},
        & \text{otherwise}
    \end{cases}
    \label{eq:getm_gate}
\end{equation}
where $\Delta\psi_a$ is the accumulated same-direction heading change,
$\psi_{\max}=75^\circ$, $N_p=8$ is the point budget, and
$V_a(\cdot)$ denotes the visibility test. The first condition is evaluated
when an in-place rotation chunk ends, whereas the latter conditions are
evaluated when a new translation sample is produced.

When the gate returns \textsc{Commit}, the current trajectory image is
finalized and the resulting after-action observation becomes a new anchor.
Subsequent execution points are represented in this new local coordinate
frame. If the heading changes between two anchors, GETM inserts a textual
transition $\Delta_{a_i\rightarrow a_{i+1}}$, such as
``Turned left about 90 degrees.'' The trajectory image records where the agent
moved within an anchor, while the transition describes how two consecutive
anchor coordinate frames are related.

At decision step $t$, the bounded GETM is
\begin{equation}
    \mathcal{M}_t =
    \left[
        H_{a_1},
        \Delta_{a_1\rightarrow a_2},
        H_{a_2},
        \ldots,
        \Delta_{a_{m-1}\rightarrow a_m},
        H_{a_m}
    \right],
    \qquad
    m \leq N_m,
    \label{eq:getm_sequence}
\end{equation}
where $N_m=8$ is the maximum number of memory images. A transition is omitted
when no meaningful heading change occurs. When the memory budget is exceeded,
the oldest committed segment is removed. GETM is thus bounded, causal, and
constructible online without future expert information.

\subsection{Canvas-VLN architecture}
\label{sec:architecture}

\begin{figure}[tbp]
    \centering
    \includegraphics[width=\linewidth]{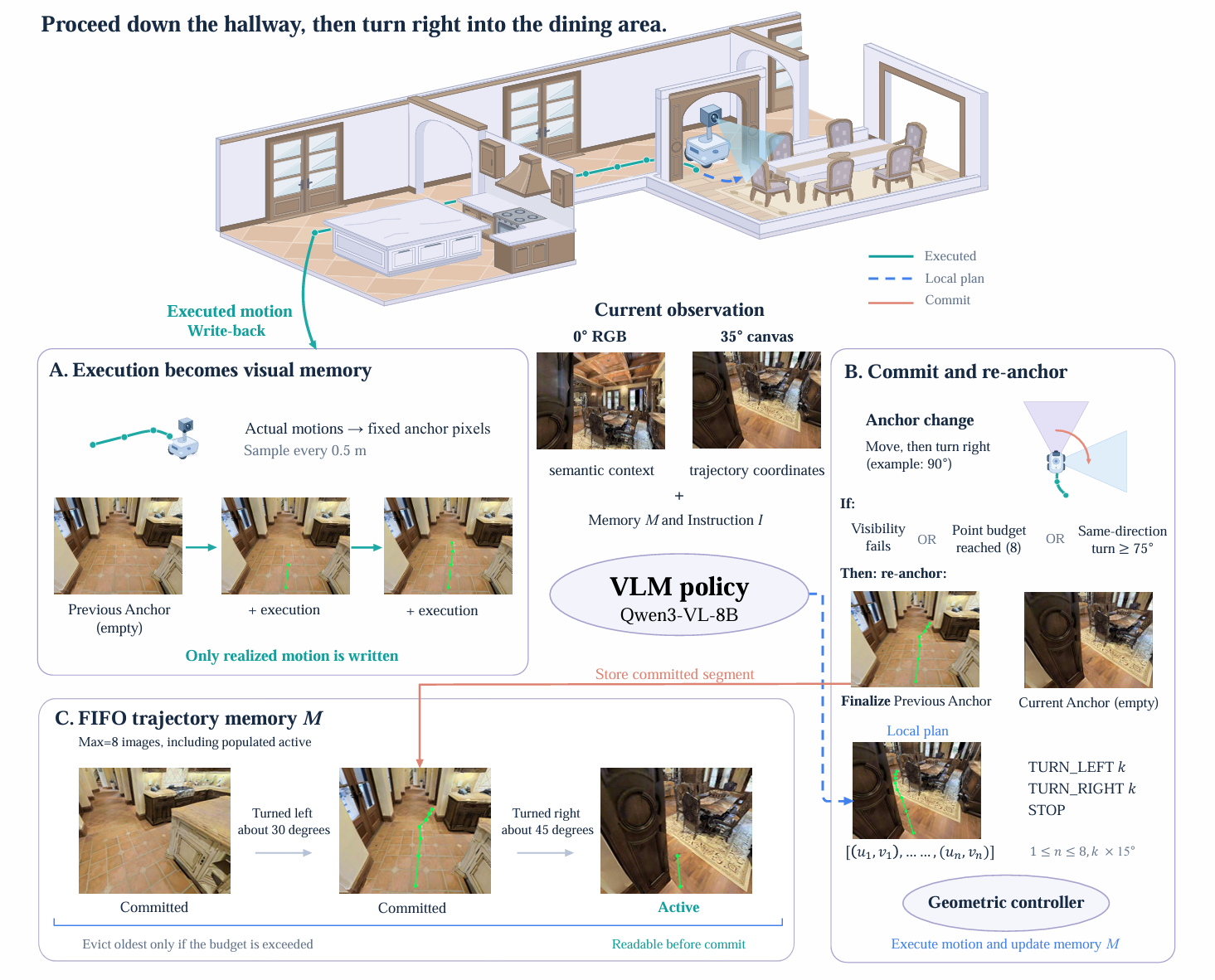}
    \caption{\textbf{Overview of Gated Execution-Trajectory Memory (GETM).}
Actually executed positions are projected and drawn on an active egocentric
anchor. A deterministic gate commits the trajectory image upon a large turn,
point-budget exhaustion, or loss of visibility, after which the current
observation initializes a new anchor. Textual turn transitions connect
successive anchor frames, forming a bounded, temporally ordered execution
memory.}
    \label{fig:architecture}
\end{figure}

As illustrated in Fig.~\ref{fig:architecture}, Canvas-VLN performs navigation
through a repeated perception--prediction--execution--memory cycle. Before
decision $t$, the model receives
\begin{equation}
    \mathcal{X}_t
=
\left(
    \mathcal{I},
    \mathcal{M}_t,
    S_t,
    O_t^{0^\circ},
    C_t^{35^\circ}
\right),
    \label{eq:canvas_input}
\end{equation}
where $\mathcal{I}$ is the instruction, $\mathcal{M}_t$ is GETM, and $S_t$ is a
short-horizon turn trace containing up to six rotations executed since the
most recent translation. The two current visual inputs have complementary
roles: $O_t^{0^\circ}$ is a horizontal RGB image that provides distant semantic and
landmark context, whereas
$C_t^{35^\circ}=\operatorname{Canvas}(O_t^{35^\circ})$ is constructed from the
$35^\circ$-pitched RGB image and defines the only coordinate frame in which
trajectory points may be predicted.

Canvas-VLN uses a single autoregressive VLM to generate one of four mutually
exclusive outputs:
\begin{equation}
    Y_t \in
    \left\{
        \begin{aligned}
            &[(u_1,v_1),\ldots,(u_n,v_n)],
            &\text{\texttt{TURN\_LEFT}}~\,k,\quad
             \text{\texttt{TURN\_RIGHT}}~\,k,\quad
             \text{\texttt{STOP}}
        \end{aligned}
    \right\}.
    \label{eq:output_space}
\end{equation}
Here, \(1\leq n\leq 8\) denotes the
number of predicted waypoints. The first form is an ordered forward trajectory containing at most eight
points in the valid region of $C_t^{35^\circ}$. The two turn commands represent
$k$ consecutive $15^\circ$ in-place rotations, with the direction specified
explicitly. The final command terminates navigation. During inference, predicted trajectory pixels are converted from canvas
coordinates to the underlying $35^\circ$ RGB coordinates and back-projected
using the current depth observation. The resulting 3D waypoints are validated
for local navigability and passed to the controller. The controller
executes a configurable prefix of the trajectory before requesting another
VLM decision. A turn command directly executes the specified rotation
primitives, while \texttt{STOP} ends the episode.
Let $\widehat{\tau}_t^{\mathrm{exec}}$ denote the complete action-level
sequence actually executed between decisions $t$ and $t+1$, including the
resulting positions, headings, and $35^\circ$ RGB-D observations. GETM is
updated after every executed environment action:
\begin{equation}
    \mathcal{M}_{t+1}
    =
    \operatorname{GETMUpdate}
    \left(
        \mathcal{M}_t,
        \widehat{\tau}_t^{\mathrm{exec}}
    \right).
    \label{eq:closed_loop_update}
\end{equation}
Therefore, unexecuted portions of the predicted trajectory are never written
into memory. After the update, the next horizontal observation
$O_{t+1}^{0^\circ}$ and trajectory canvas $C_{t+1}^{35^\circ}$ are constructed, and the
same decision cycle is repeated. 

\subsection{Training supervision and data construction}
We train \method{} on 1,247,361 decision-level SFT samples collected from 30,815 navigation episodes. We construct expert demonstrations exclusively from the official training
splits of R2R-CE and RxR-CE. Decision states
are created at the initial and terminal poses, at the boundaries of
consecutive in-place rotation chunks, and after every four forward actions.
At these states, we store a $35^\circ$-pitched RGB-D observation and a horizontal
RGB. Depth and camera
geometry are used to construct supervision and execute predicted trajectories,
but are not provided to the vision-language model. The supervision target is determined by the next expert behavior. A consecutive rotation chunk is represented as
\texttt{TURN\_LEFT}~\(k\) or
\texttt{TURN\_RIGHT}~\(k\), where \(k\) is the number of
\(15^\circ\) rotations,
and the terminal state is represented as \texttt{STOP}. For forward motion,
future expert positions are sampled at approximately $0.5\,\mathrm{m}$
intervals, projected onto the current trajectory canvas, and filtered using
image bounds and depth consistency. At most eight ordered trajectory points
are retained.

Gated execution-trajectory memory (GETM) supervision is constructed by replaying each expert trajectory through
the same memory update procedure used during inference. After every expert
environment action, the memory is updated using the resulting position,
heading, and $35^\circ$ RGB-D observation. The current memory snapshot is then
stored at every decision state. The
GETM used during inference records motion actually executed by the learned
policy.







\section{Experiments}


\subsection{Experimental setup}

\paragraph{Simulation environments and metrics.}
We evaluate Canvas-VLN on the R2R-CE Val-Unseen and RxR-CE Val-Unseen, two standard continuous-environment VLN
benchmarks. Both benchmarks use real indoor environments from Matterport3D~\citep{matterport3d}
and are executed in Habitat~\citep{habitat}. Following prior work, we report Navigation Error (NE), Oracle Success
(OS), Success Rate (SR), Success weighted by Path Length
(SPL)~\citep{anderson2018evaluation}, and normalized Dynamic Time Warping (nDTW)~\citep{ndtw}.

\paragraph{Real-world evaluation setup.}
We deploy Canvas-VLN on a custom-built mobile robot running ROS~2
Humble, with two Intel RealSense D455 RGB-D cameras providing the
horizontal semantic and downward-tilted trajectory views. An onboard
laptop with an NVIDIA RTX~5090 runs the \method{} model, while the geometric
controller converts predicted pixel trajectories into robot motion
commands.



\subsection{Main results}
\paragraph{Results on VLN-CE benchmark.}
We compare against panoramic methods~\citep{hpn+dn,hong2022bridging,gridmm},
geometry-assisted methods~\citep{mapnav,g3dlf,navid4d,instructnav,canav,
navmorph,sc2wm}, and single-RGB methods~\citep{sim2real,navid,uni-navid,
NaVILA,streamvln,gavln,janusvln,futurenav,goal2pixel,trajvln} in Table~\ref{tab:r2r_main_results}. 
On the relatively short-horizon R2R-CE benchmark, Canvas-VLN achieves competitive performance without using additional training data, obtaining an SR of 53.8\% and an SPL of 48.0\%. Its SR remains within 1.7 percentage points of the strongest prior method trained without additional data. These results indicate that introducing explicit execution
memory preserves competitive navigation accuracy on shorter routes.

The advantage of Canvas-VLN becomes substantially more pronounced on RxR-CE, which contains longer trajectories and requires more sustained instruction-progress tracking. Among methods trained only on the standard R2R-CE and RxR-CE data, Canvas-VLN establishes a new state of the art across all reported metrics, achieving SR of 60.6\% and SPL of 49.8\%. Compared with the strongest previous additional-data-free result for each metric, Canvas-VLN reduces NE by 0.77\,m and improves SR, SPL, and nDTW by 7.3, 4.4, and 4.3 percentage points, respectively. Notably, it also outperforms all listed methods that use additional training data on the RxR-CE metrics. This performance pattern suggests that the benefit of explicit execution-trajectory memory is more evident under the longer-horizon navigation demands of RxR-CE. All Canvas-VLN memory variants use the same depth/pose interface and navmesh-assisted waypoint controller~\ref{app:controller}.
\definecolor{venuegray}{RGB}{120,120,120}

\newcommand{\venue}[1]{%
    \nobreak\hspace{0.2em}%
    {\color{venuegray}[#1]}%
}

\begin{table}[t]
\setlength{\belowcaptionskip}{\baselineskip}
\caption{
Comparison with SOTA methods on R2R-CE and RxR-CE Val-Unseen. Additional data includes training data beyond the standard
R2R/RxR-CE expert trajectories (e.g., ScaleVLN, EnvDrop, DAgger,
and general VQA data \citep{scalevln,envdrop,dagger}). Following \citet{janusvln}, a training sample
is counted at the action level for navigation data or as a QA pair
for VQA data. Generic foundation-model pre-training data is excluded.
}

\label{tab:r2r_main_results}
\centering

\setlength{\tabcolsep}{2.25pt}
\renewcommand{\arraystretch}{1.08}


\begin{tabular}{@{}l|cccc|cccc|r@{}}
\toprule

\multirow{2}{*}{\textbf{Method}}
&
\multicolumn{4}{c|}{\textbf{R2R Val-Unseen}}
&
\multicolumn{4}{c|}{\textbf{RxR Val-Unseen}}
&
\multicolumn{1}{c}{\textbf{Training}}
\\

\cmidrule(lr){2-5}
\cmidrule(lr){6-9}
\cmidrule(l){10-10}

&
\textbf{NE}$\downarrow$
&
\textbf{OS}$\uparrow$
&
\textbf{SR}$\uparrow$
&
\textbf{SPL}$\uparrow$
&
\textbf{NE}$\downarrow$
&
\textbf{SR}$\uparrow$
&
\textbf{SPL}$\uparrow$
&
\textbf{nDTW}$\uparrow$
&
\textbf{Additional Data}\\

\midrule

HPN+DN\venue{ICCV'21}
& 6.31 & 40.0 & 36.0 & 34.0
& -- & -- & -- & -- & -- \\

CWP-CMA\venue{CVPR'22}
& 6.20 & 52.0 & 41.0 & 36.0
& -- & -- & -- & -- & -- \\

VLN$\circlearrowright$BERT\venue{CVPR'22}
& 5.74 & 53.0 & 44.0 & 39.0
& -- & -- & -- & -- & -- \\

GridMM\venue{ICCV'23}
& 5.11 & 61.0 & 49.0 & 41.0
& -- & -- & -- & -- & -- \\

\midrule

MapNav\venue{ACL'25}
& 4.93 & 53.0 & 39.7 & 37.2
& -- & -- & -- & -- & -- \\

g3D-LF\venue{CVPR'25}
& 5.70 & 59.5 & 47.2 & 34.6
& -- & -- & -- & -- & -- \\

NaVid-4D\venue{ICRA'25}
& 5.99 & 55.7 & 43.8 & 37.1
& -- & -- & -- & -- & $>1507$K \\

InstructNav\venue{CoRL'24}
& 6.89 & -- & 31.0 & 24.0
& -- & -- & -- & -- & 0K \\

CA-Nav\venue{TPAMI'25}
& 7.58 & 48.0 & 25.3 & 10.8
& 10.37 & 19.0 & 6.0 & 13.5 & 0K \\

NavMorph\venue{ICCV'25}
& 5.75 & 56.9 & 47.9 & 33.2
& 8.85 & 30.8 & 22.8 & 44.2 & -- \\

SC$^{2}$-WM\venue{ICML'26}
& 5.37 & 58.8 & 50.9 & 37.2
& 8.36 & 35.8 & 27.2 & 44.9 & -- \\
\midrule


Sim2Real\venue{CoRL'24}
& 5.95 & 55.8 & 44.9 & 30.4
& 8.79 & 36.7 & 25.5 & 18.1 & 0K \\

NaVid\venue{RSS'24}
& 5.47 & 49.1 & 37.4 & 35.9
& 8.41 & 23.8 & 21.2 & -- & 953K \\

Uni-NaVid\venue{RSS'25}
& 5.58 & 53.3 & 47.0 & 42.7
& 6.24 & 48.7 & 40.9 & -- & 3577K \\

NaVILA$^{*}$\venue{RSS'25}
& 5.37 & 57.6 & 49.7 & 45.5
& -- & -- & -- & -- & 12574K \\

NaVILA\venue{RSS'25}
& 5.22 & 62.5 & 54.0 & 49.0
& 6.77 & 49.3 & 44.0 & 58.8 & 13132K \\

StreamVLN\venue{ICRA'26}
& 4.98 & 64.2 & 56.9 & 51.9
& 6.22 & 52.9 & 46.0 & 61.9 & $\sim$26330K \\

GA-VLN\venue{CVPR'26}
& 4.80 & 67.6 & 61.0 & 55.2 & 5.88 & 55.4 & 45.2 & -- & $>9207$K \\

JanusVLN$^{*}$\venue{ICLR'26}
& 5.17 & 58.0 & 52.8 & 49.2 & 6.46 & 51.4 & 44.3 & 59.1 & 0K \\

JanusVLN\venue{ICLR'26}
& 4.78 & 65.2 & 60.5 & 56.8
& 6.06 & 56.2 & 47.5 & 62.1 & 10692K \\

FutureNav-8B$^{\dagger}$\venue{arXiv'26}
& 5.15 & 61.6 & 55.5 & 51.4
& 5.93 & 53.3 & 45.4 & 59.8 & 0K \\

\midrule

Goal2Pixel\venue{arXiv'26}
& 4.80 & 58.3 & 53.9 & 52.7 & 6.91 & 48.1 & 44.7 & 63.0 & 0K \\

Traj-VLN\venue{arXiv'26}
& 4.74 & 66.2 & 58.4 & 52.2
& 6.02 & 52.6 & 43.4 & 62.8 & $\sim$1140K \\

\midrule

\textbf{Canvas-VLN (Ours)}
& 5.45 & 61.2 & 53.8 & 48.0 & \textbf{5.16} & \textbf{60.6} & \textbf{49.8} & \textbf{67.3} & 0K \\

\bottomrule
\end{tabular}%

\vspace{2pt}
\begin{minipage}{\linewidth}
\textit{Note:}
``--'' denotes an unreported result. In the Additional Data column,
it indicates that the amount is unavailable or cannot be reliably converted
to the unified action/QA-level count. \(\sim\) denotes an approximate value,
and \(>\) denotes a lower bound. \(^{*}\) denotes variants trained without
additional navigation data; other external data may still be used.
\(^{\dagger}\) denotes the FutureNav-8B variant trained only on the standard
R2R-CE/RxR-CE expert trajectories.
\end{minipage}
\end{table}

\begin{figure}[t]
    \centering
    \includegraphics[width=\linewidth]{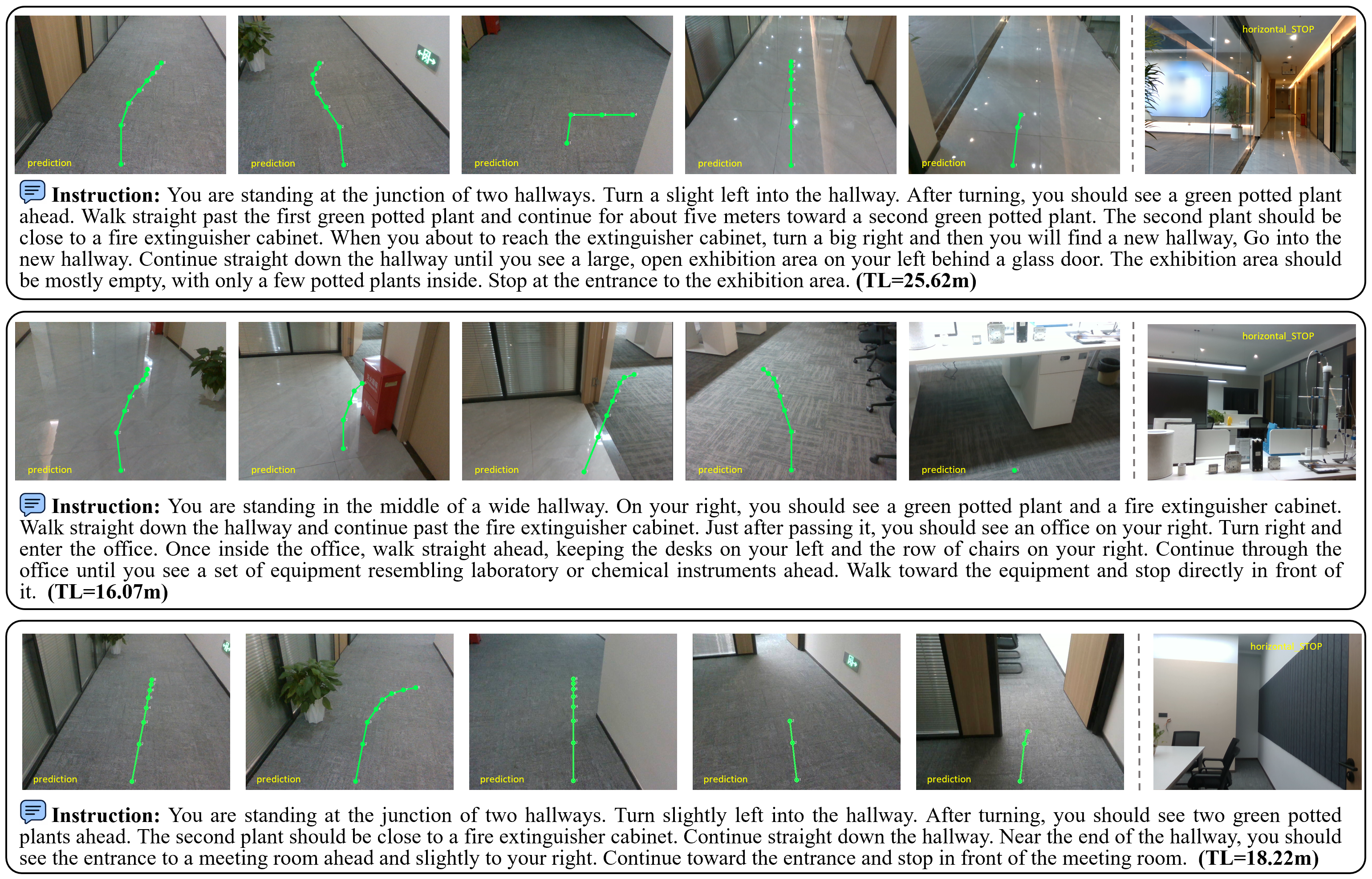}
    \caption{Qualitative results of Canvas-VLN in the real-world.}
    \label{fig:realrobot}
\end{figure}

\paragraph{Real-world results.}
\begin{table}[tbp]
\setlength{\belowcaptionskip}{\baselineskip}
\centering
\caption{
Real-world navigation results. Prior results are taken from the
original papers and serve as contextual references: platforms,
environments, and success criteria differ. Extra-data FT denotes
policy fine-tuning with data beyond standard R2R/RxR-CE expert
trajectories. EvoNav~\citep{evonav} uses Gemini-2.5-Pro; its overall SR is
computed from four equally sized scene evaluations. Canvas-VLN
evaluates 16 routes with three trials each.
}
\label{tab:realrobot_results}
\setlength{\tabcolsep}{4pt}
\renewcommand{\arraystretch}{1.08}

\begin{tabular}{l|l|rr}
\toprule
\textbf{Method}
& \textbf{Training regime}
& \textbf{Trials}
& \textbf{SR (\%)} \\
\midrule
NaVid\venue{RSS'24}
& Extra-data FT & 200 & $\sim$66 \\
NaVILA\venue{RSS'25}
& Extra-data FT & 75 & 88.0 \\
EvoNav\venue{CVPR'26}
& Zero-shot & 80 & 37.5 \\
\midrule
Canvas-VLN (Ours)
& R2R/RxR-CE only & 48 & 64.6 \\
\bottomrule
\end{tabular}
\end{table}
We evaluate Canvas-VLN on 16 routes across six environments—four office buildings and two outdoor environments—with three evaluated trials per route. A trial succeeds when the model issues STOP within 3\,m of the goal and the target is visible in the final camera image. Canvas-VLN succeeds in 31 of 48 evaluated trials (64.6\% SR), using only standard R2R/RxR-CE expert demonstrations for navigation-policy training. Table~\ref{tab:realrobot_results} provides published results from other systems as contextual references across different platforms and protocols. Figure~\ref{fig:realrobot} shows three illustrative successful runs, and Appendix~\ref{app:more_realrobot_results} presents further examples and failure analyses.
\subsection{Ablation study}
\paragraph{Contributions of execution memory and horizontal context.}
Tables~\ref{tab:memory_cues} and~\ref{tab:memory_strategy} evaluate the
main components of Canvas-VLN under a matched evaluation protocol.
Compared with Raw Anchor, full GETM improves SR/SPL by 1.74/2.04 points
on R2R-CE and by 1.61/1.49 points on RxR-CE, with corresponding nDTW
gains of 0.98 and 1.31 points. Raw Anchor outperforms Recent Raw by 10.11/9.53 percentage points in SR/SPL on R2R-CE and 7.33/6.48 points on RxR-CE, supporting gated anchor retention over a recent-frame window.

Table~\ref{tab:memory_cues} disentangles trajectory overlays and
cross-anchor transition text. On R2R-CE, removing transition text leaves
performance essentially unchanged, while removing overlays improves
SR by 0.92 points but reduces SPL/nDTW by 0.67/1.11 points. On RxR-CE,
removing overlays reduces SR/SPL/nDTW by 1.26/1.01/0.67 points, whereas
removing transition text produces larger reductions of
4.22/3.17/2.40 points. The latter variant also performs worse than
Raw Anchor despite retaining trajectory overlays. These results
highlight the complementary roles of the two memory cues: overlays
record execution progress, while transition text helps relate
trajectory segments expressed in different anchor-centric coordinate
frames.

Removing the horizontal RGB view also produces a larger degradation
on the longer-horizon RxR-CE benchmark. SR/SPL decrease by 1.57/1.60
points on R2R-CE and by 3.90/3.29 points on RxR-CE, while nDTW
decreases by 2.30 and 2.05 points, respectively. These results suggest
that the trajectory canvas provides the geometric action space,
while the horizontal view supplies complementary scene and landmark
information that becomes increasingly important over long routes.

\begin{table}[t]
\setlength{\belowcaptionskip}{\baselineskip}
\centering
\caption{
Factorial ablation of trajectory overlays and cross-anchor transition
text under the same GETM gating rules. 
}
\label{tab:memory_cues}
\setlength{\tabcolsep}{3.5pt}
\renewcommand{\arraystretch}{1.08}
\begin{tabular}{cc|ccc|ccc}
\toprule
\multirow{2}{*}{\textbf{Overlay}}
& \multirow{2}{*}{\textbf{Transition}}
& \multicolumn{3}{c|}{\textbf{R2R-CE}}
& \multicolumn{3}{c}{\textbf{RxR-CE}} \\
\cmidrule(lr){3-5}\cmidrule(lr){6-8}
& & \textbf{SR}$\uparrow$
  & \textbf{SPL}$\uparrow$
  & \textbf{nDTW}$\uparrow$
  & \textbf{SR}$\uparrow$
  & \textbf{SPL}$\uparrow$
  & \textbf{nDTW}$\uparrow$ \\
\midrule
\xmark & \xmark
& 52.09 & 45.99 & 61.18
& 58.95 & 48.28 & 66.01 \\

\cmark & \xmark
& 54.00 & 47.99 & 62.12
& 56.34 & 46.60 & 64.92 \\

\xmark & \cmark
& \textbf{54.75} & 47.36 & 61.05
& 59.30 & 48.76 & 66.65 \\

\cmark & \cmark
& 53.83 & \textbf{48.03} & \textbf{62.16}
& \textbf{60.56} & \textbf{49.77} & \textbf{67.32} \\
\bottomrule
\end{tabular}
\end{table}
\begin{table}[tbp]
\setlength{\belowcaptionskip}{\baselineskip}
\centering
\caption{
Memory-strategy comparisons and horizontal-view ablation under a
matched protocol on Val-Unseen. Recent Raw retains the eight most
recent historical decision-frame RGB observations; Raw Anchor uses
GETM's gated anchors without overlays or transition text.
}
\label{tab:memory_strategy}

\setlength{\tabcolsep}{3.5pt}
\renewcommand{\arraystretch}{1.08}
\begin{tabular}{l|ccc|ccc}
\toprule
\multirow{2}{*}{\textbf{Variant}}
& \multicolumn{3}{c|}{\textbf{R2R-CE}}
& \multicolumn{3}{c}{\textbf{RxR-CE}} \\
\cmidrule(lr){2-4}\cmidrule(lr){5-7}
& \textbf{SR}$\uparrow$
& \textbf{SPL}$\uparrow$
& \textbf{nDTW}$\uparrow$
& \textbf{SR}$\uparrow$
& \textbf{SPL}$\uparrow$
& \textbf{nDTW}$\uparrow$ \\
\midrule
Full Canvas-VLN
& 53.83 & 48.03 & 62.16
& 60.56 & 49.77 & 67.32 \\

Raw Anchor
& 52.09 & 45.99 & 61.18
& 58.95 & 48.28 & 66.01 \\

Recent Raw
& 41.98 & 36.46 & 53.11
& 51.62 & 41.80 & 58.76 \\

\midrule
w/o Horizontal RGB
& 52.26 & 46.43 & 59.86
& 56.66 & 46.48 & 65.27 \\
\bottomrule
\end{tabular}
\end{table}



\paragraph{Effect across navigation horizons.}
\begin{table}[h]
\setlength{\belowcaptionskip}{\baselineskip}

\caption{
GETM gains over Raw Anchor on the reachable RxR-CE Val-Unseen
episodes, grouped into equal-sized quartiles by reference-path length:
Q1 ($\leq 8.22\,\mathrm{m}$), Q2 ($8.22$--$13.75\,\mathrm{m}$),
Q3 ($13.75$--$20.04\,\mathrm{m}$), and Q4
($>20.04\,\mathrm{m}$). Values denote GETM minus Raw Anchor in
percentage points.
}
\label{tab:rxr_length_quartiles}

\centering
\begin{tabular}{l|rrrr}
\toprule
\textbf{Metric}
& \textbf{Q1}
& \textbf{Q2}
& \textbf{Q3}
& \textbf{Q4} \\
\midrule
$\Delta\mathrm{SR}$  & $+2.24$ & $-1.23$ & $+4.26$ & $+1.34$ \\
$\Delta\mathrm{SPL}$ & $+2.03$ & $-0.47$ & $+3.38$ & $+1.21$ \\
\bottomrule
\end{tabular}
\end{table}
Table~\ref{tab:rxr_length_quartiles} stratifies the paired RxR-CE episodes by reference-path length. GETM achieves its largest gains in Q3 (+4.26 pp SR and +3.38 pp SPL) and remains beneficial in Q4 (+1.34 pp and +1.21 pp). Collectively, Q3–Q4 outperform Raw Memory by 2.80 pp in SR and 2.29 pp in SPL, indicating that GETM’s advantage is concentrated on longer paths and is consistent with the value of explicit execution history over extended navigation horizons. Appendix~\ref{app:navigation_horizons} reports absolute performance and uncertainty.

\section{Conclusion}
In this work, we introduce \method{}, an execution-aware framework
for continuous vision-and-language navigation. At its core, Gated
Execution-Trajectory Memory (GETM) transforms the agent's actual motion into
bounded visual history, allowing past execution and future planning to share
a common pixel-trajectory representation. By committing a local trajectory
memory when its anchor can no longer represent the executed motion compactly
and connecting successive local frames through explicit transitions, GETM
preserves navigation progress without relying on future information or
storing unexecuted plans. Canvas-VLN further combines complementary semantic
and trajectory views with a unified autoregressive action interface, enabling
closed-loop prediction, execution, and memory updating. Experiments on
R2R-CE and RxR-CE show that Canvas-VLN remains competitive on shorter routes
and achieves state-of-the-art performance on long-horizon navigation among
methods trained without additional data. Overall, Canvas-VLN demonstrates that
execution-grounded trajectory memory provides a simple and effective
direction for long-horizon embodied navigation.

\FloatBarrier
\bibliography{references}

@InProceedings{gavln,
    author    = {Yang, Jiahao and Wang, Zihan and Li, Xiangyang and Zhu, Xing and Shen, Yujun and Xu, Yinghao and Jiang, Shuqiang},
    title     = {{GA-VLN}: Geometry-Aware {BEV} Representation for Efficient Vision-Language Navigation},
    booktitle = {Proceedings of the IEEE/CVF Conference on Computer Vision and Pattern Recognition (CVPR)},
    month     = {June},
    year      = {2026},
    pages     = {40053--40063}
}

@inproceedings{streamvln,
  title     = {{StreamVLN}: Streaming Vision-and-Language Navigation via {SlowFast} Context Modeling},
  author    = {Wei, Meng and Wan, Chenyang and Yu, Xiqian and Wang, Tai and Yang, Yuqiang and Mao, Xiaohan and Zhu, Chenming and Cai, Wenzhe and Wang, Hanqing and Chen, Yilun and Liu, Xihui and Pang, Jiangmiao},
  booktitle = {2026 IEEE International Conference on Robotics and
               Automation (ICRA)},
  year      = {2026},
  url       = {https://arxiv.org/abs/2507.05240}
}

@misc{route2step,
  title         = {From Routes to Steps: Separating Semantic Progress from Local Execution in Vision-and-Language Navigation},
  author = {Huang, Xiangyun and
          Wang, Xiangchen and
          Lin, Runfeng and
          Xu, Yihao and
          Huang, Kangyu and
          Jiang, Hengchen and
          Dong, Xiwang and
          Lin, Jiarong},
  year          = {2026},
  eprint        = {2608.03143},
  archivePrefix = {arXiv},
  primaryClass  = {cs.CV},
  url           = {https://arxiv.org/abs/2608.03143},
  howpublished={arXiv preprint arXiv:2608.03143}
}

@inproceedings{janusvln,
  title     = {{JanusVLN}: Decoupling Semantics and Spatiality with Dual Implicit Memory for Vision-Language Navigation},
  author    = {Zeng, Shuang and Qi, Dekang and Chang, Xinyuan
               and Xiong, Feng and Xie, Shichao and Wu, Xiaolong
               and Liang, Shiyi and Xu, Mu and Wei, Xing},
  booktitle = {The Fourteenth International Conference on Learning Representations},
  year      = {2026},
  url       = {https://openreview.net/forum?id=RnuB0Nlbd5}
}

@InProceedings{r2r-vln,
author = {Anderson, Peter and Wu, Qi and Teney, Damien and Bruce, Jake and Johnson, Mark and Sünderhauf, Niko and Reid, Ian and Gould, Stephen and van den Hengel, Anton},
title = {Vision-and-Language Navigation: Interpreting Visually-Grounded Navigation Instructions in Real Environments},
booktitle = {Proceedings of the IEEE Conference on Computer Vision and Pattern Recognition (CVPR)},
month = {June},
year = {2018},
pages = {3674--3683}
}

@article{qwen3vl,
  title   = {{Qwen3-VL} Technical Report},
  author  = {Shuai Bai and Yuxuan Cai and Ruizhe Chen and Keqin Chen
             and Xionghui Chen and Zesen Cheng and Lianghao Deng
             and Wei Ding and Chang Gao and Chunjiang Ge and Wenbin Ge
             and Zhifang Guo and Qidong Huang and Jie Huang and Fei Huang
             and Binyuan Hui and Shutong Jiang and Zhaohai Li
             and Mingsheng Li and Mei Li and Kaixin Li and Zicheng Lin
             and Junyang Lin and Xuejing Liu and Jiawei Liu
             and Chenglong Liu and Yang Liu and Dayiheng Liu
             and Shixuan Liu and Dunjie Lu and Ruilin Luo and Chenxu Lv
             and Rui Men and Lingchen Meng and Xuancheng Ren
             and Xingzhang Ren and Sibo Song and Yuchong Sun
             and Jun Tang and Jianhong Tu and Jianqiang Wan
             and Peng Wang and Pengfei Wang and Qiuyue Wang
             and Yuxuan Wang and Tianbao Xie and Yiheng Xu
             and Haiyang Xu and Jin Xu and Zhibo Yang and Mingkun Yang
             and Jianxin Yang and An Yang and Bowen Yu and Fei Zhang
             and Hang Zhang and Xi Zhang and Bo Zheng and Humen Zhong
             and Jingren Zhou and Fan Zhou and Jing Zhou
             and Yuanzhi Zhu and Ke Zhu},
  journal = {arXiv preprint arXiv:2511.21631},
  year    = {2025}
}

@INPROCEEDINGS{NaVILA, 
    AUTHOR    = {An-Chieh Cheng AND Yandong Ji AND Zhaojing Yang AND Zaitian Gongye AND Xueyan Zou AND Jan Kautz AND Erdem Biyik AND Hongxu Yin AND Sifei Liu AND Xiaolong Wang}, 
    TITLE     = {{NaVILA: Legged Robot Vision-Language-Action Model for Navigation}}, 
    BOOKTITLE = {Proceedings of Robotics: Science and Systems}, 
    YEAR      = {2025}, 
    ADDRESS   = {Los Angeles, CA, USA}, 
    MONTH     = {June}, 
    DOI       = {10.15607/RSS.2025.XXI.018} 
}

@inproceedings{vln-ce,
  title={Beyond the Nav-Graph: Vision and Language Navigation in Continuous Environments},
  author={Jacob Krantz and Erik Wijmans and Arjun Majumdar and Dhruv Batra and Stefan Lee},
  booktitle={European Conference on Computer Vision (ECCV)},
  year={2020},
  pages={104--120},
  publisher={Springer},
 }

@inproceedings{rxr,
  title={Room-Across-Room: Multilingual Vision-and-Language Navigation with Dense Spatiotemporal Grounding},
  author={Ku, Alexander and Anderson, Peter and Patel, Roma and Ie, Eugene and Baldridge, Jason},
  booktitle={Proceedings of the 2020 Conference on Empirical Methods in Natural Language Processing (EMNLP)},
  pages={4392--4412},
  month={November},
  address={Online},
  year={2020},
  publisher = {Association for Computational Linguistics},
doi       = {10.18653/v1/2020.emnlp-main.356},
url       = {https://aclanthology.org/2020.emnlp-main.356/}
}

@InProceedings{dagger,
  title = 	 {A Reduction of Imitation Learning and Structured Prediction to No-Regret Online Learning},
  author = 	 {Ross, Stephane and Gordon, Geoffrey and Bagnell, Drew},
  booktitle = 	 {Proceedings of the Fourteenth International Conference on Artificial Intelligence and Statistics},
  pages = 	 {627--635},
  year = 	 {2011},
  editor = 	 {Gordon, Geoffrey and Dunson, David and Dudík, Miroslav},
  volume = 	 {15},
  series = 	 {Proceedings of Machine Learning Research},
  address = 	 {Fort Lauderdale, FL, USA},
  month = 	 {11--13 Apr},
  publisher =    {PMLR},
  url = 	 {https://proceedings.mlr.press/v15/ross11a.html}
}

@inproceedings{g3dlf,
  title = {{g3D-LF}: Generalizable {3D}-Language Feature Fields
         for Embodied Tasks},
  author={Wang, Zihan and Lee, Gim Hee},
  booktitle={Proceedings of the Computer Vision and Pattern Recognition Conference},
  pages={14191--14202},
  year={2025}
}

@inproceedings{scalevln,
  title     = {Scaling Data Generation in Vision-and-Language Navigation},
  author    = {Wang, Zun and Li, Jialu and Hong, Yicong
               and Wang, Yi and Wu, Qi and Bansal, Mohit
               and Gould, Stephen and Tan, Hao and Qiao, Yu},
  booktitle = {Proceedings of the IEEE/CVF International Conference
               on Computer Vision (ICCV)},
  pages     = {12009--12020},
  month     = {October},
  year      = {2023}
}

@inproceedings{gridmm,
  title={{GridMM}: Grid memory map for vision-and-language navigation},
  author={Wang, Zihan and Li, Xiangyang and Yang, Jiahao and Liu, Yeqi and Jiang, Shuqiang},
  booktitle={Proceedings of the IEEE/CVF International Conference on Computer Vision},
  pages={15625--15636},
  year={2023}
}

@inproceedings{mapnav,
    title = "{M}ap{N}av: A Novel Memory Representation via Annotated Semantic Maps for {VLM}-based Vision-and-Language Navigation",
    author = "Zhang, Lingfeng  and
      Hao, Xiaoshuai  and
      Xu, Qinwen  and
      Zhang, Qiang  and
      Zhang, Xinyao  and
      Wang, Pengwei  and
      Zhang, Jing  and
      Wang, Zhongyuan  and
      Zhang, Shanghang  and
      Xu, Renjing",
    editor = "Che, Wanxiang  and
      Nabende, Joyce  and
      Shutova, Ekaterina  and
      Pilehvar, Mohammad Taher",
    booktitle = "Proceedings of the 63rd Annual Meeting of the Association for Computational Linguistics (Volume 1: Long Papers)",
    month = jul,
    year = "2025",
    address = "Vienna, Austria",
    publisher = "Association for Computational Linguistics",
    url = "https://aclanthology.org/2025.acl-long.638/",
    doi = "10.18653/v1/2025.acl-long.638",
    pages = "13032--13056",
    ISBN = "979-8-89176-251-0"
}

@INPROCEEDINGS{navid, 
    AUTHOR    = {Jiazhao Zhang AND Kunyu Wang AND Rongtao Xu AND Gengze Zhou AND Yicong Hong AND Xiaomeng Fang AND Qi Wu AND Zhizheng Zhang AND He Wang}, 
    TITLE     = {{NaVid: Video-based VLM Plans the Next Step for Vision-and-Language Navigation}}, 
    BOOKTITLE = {Proceedings of Robotics: Science and Systems}, 
    YEAR      = {2024}, 
    ADDRESS   = {Delft, Netherlands}, 
    MONTH     = {July}, 
    DOI       = {10.15607/RSS.2024.XX.079} 
}

@INPROCEEDINGS{uni-navid, 
    AUTHOR    = {Jiazhao Zhang AND Kunyu Wang AND Shaoan Wang AND Minghan Li AND Haoran Liu AND Songlin Wei AND Zhongyuan Wang AND Zhizheng Zhang AND He Wang}, 
    TITLE     = {{Uni-NaVid: A Video-based Vision-Language-Action Model for Unifying Embodied Navigation Tasks}}, 
    BOOKTITLE = {Proceedings of Robotics: Science and Systems}, 
    YEAR      = {2025}, 
    ADDRESS   = {Los Angeles, CA, USA}, 
    MONTH     = {June}, 
    DOI       = {10.15607/RSS.2025.XXI.013} 
}

@article{futurenav,
  title={{FutureNav}: Unified World-Action Modeling for Vision-and-Language Navigation},
  author={Zhang, Lingfeng and Gong, Zeying and Hao, Xiaoshuai and Fu, Haoxiang and Zhang, Qiang and Zhou, Mingliang and Ye, Hangjun and Liang, Xiaojun and Liang, Junwei and Ding, Wenbo},
  journal={arXiv preprint arXiv:2606.30367},
  year={2026}
}

@article{goal2pixel,
  title         = {{Goal2Pixel}: Grounding Goals to Pixels for Vision-Language Navigation},
  author        = {Bao, Muyi and Cai, Yuxin and Xu, Hang and Li, Zongtai and He, Jinxi and Tang, Jingfan and Lv, Chen and Zhang, Ji and Xie, Yaqi and Wang, Wenshan},
  journal       = {arXiv preprint arXiv:2606.01621},
  year          = {2026},
  eprint        = {2606.01621},
  archivePrefix = {arXiv},
  primaryClass  = {cs.CV},
  doi           = {10.48550/arXiv.2606.01621}
}

@article{trajvln,
  title         = {{Traj-VLN}: Learning Pixel-Space Interaction via Autoregressive Trajectory Generation},
  author        = {Fu, Changfei and Chen, Guangcheng and Gu, Aoxiang and Liang, Haoxiang and Xu, Wenjun and Zhang, Hong},
  journal       = {arXiv preprint arXiv:2607.10744},
  year          = {2026},
  eprint        = {2607.10744},
  archivePrefix = {arXiv},
  primaryClass  = {cs.CV},
  doi ={10.48550/arXiv.2607.10744},
  url={https://arxiv.org/abs/2607.10744}
}

@inproceedings{navid4d,
    title={{NaVid-4D}: Unleashing Spatial Intelligence in Egocentric {RGB-D} Videos for Vision-and-Language Navigation},
    author={Liu, Haoran and Wan, Weikang and Yu, Xiqian and Li, Minghan and Zhang, Jiazhao and Zhao, Bo and Chen, Zhibo and Wang, Zhongyuan and Zhang, Zhizheng and Wang, He},
    booktitle={2025 IEEE International Conference on Robotics and Automation (ICRA)},
    year={2025},
    pages={10607--10615},
    doi={10.1109/ICRA55743.2025.11128467}
  }

@inproceedings{hong2022bridging,
  author    = {Hong, Yicong and Wang, Zun and Wu, Qi and Gould, Stephen},
  title     = {Bridging the Gap Between Learning in Discrete and Continuous
               Environments for Vision-and-Language Navigation},
  booktitle = {Proceedings of the IEEE/CVF Conference on Computer Vision and
               Pattern Recognition},
  pages     = {15439--15449},
  month     = {June},
  year      = {2022}
}

@InProceedings{hpn+dn,
    author    = {Krantz, Jacob and Gokaslan, Aaron and Batra, Dhruv and Lee, Stefan and Maksymets, Oleksandr},
    title     = {Waypoint Models for Instruction-Guided Navigation in Continuous Environments},
    booktitle = {Proceedings of the IEEE/CVF International Conference on Computer Vision (ICCV)},
    month     = {October},
    year      = {2021},
    pages     = {15162--15171}
}

@InProceedings{sim2real,
  title = 	 {Sim-to-Real Transfer via 3D Feature Fields for Vision-and-Language Navigation},
  author =       {Wang, Zihan and Li, Xiangyang and Yang, Jiahao and Liu, Yeqi and Jiang, Shuqiang},
  booktitle = 	 {Proceedings of The 8th Conference on Robot Learning},
  pages = 	 {2982--2995},
  year = 	 {2025},
  editor = 	 {Agrawal, Pulkit and Kroemer, Oliver and Burgard, Wolfram},
  volume = 	 {270},
  series = 	 {Proceedings of Machine Learning Research},
  month = 	 {06--09 Nov},
  publisher =    {PMLR},
  url = 	 {https://proceedings.mlr.press/v270/wang25i.html}
}

@inproceedings{
  dualvln,
  title={{Ground Slow, Move Fast}: A Dual-System Foundation Model for Generalizable Vision-Language Navigation},
  author={Meng Wei and Chenyang Wan and Jiaqi Peng and Xiqian Yu and Yuqiang Yang and Delin Feng and Wenzhe Cai and Chenming Zhu and Tai Wang and Jiangmiao Pang and Xihui Liu},
  booktitle={The Fourteenth International Conference on Learning Representations},
  year={2026},
  url={https://openreview.net/forum?id=GK4rznYwhn}
}

@misc{sedualvln,
      title={{SEDualVLN}: A Spatially-Enhanced Dual-System for Vision-Language Navigation}, 
      author={Jingzhi Huang and Junkai Huang and Wenxuan Song and Haoyang Yang and Hailong Huang and Haoang Li and Yi Wang},
      year={2026},
      eprint={2605.17249},
      archivePrefix={arXiv},
      primaryClass={cs.RO},
      url={https://arxiv.org/abs/2605.17249},
      howpublished={arXiv preprint arXiv:2605.17249}
}

@InProceedings{vln-bert,
    author    = {Hong, Yicong and Wu, Qi and Qi, Yuankai and Rodriguez-Opazo, Cristian and Gould, Stephen},
    title     = {{VLN BERT}: A Recurrent {Vision-and-Language} {BERT} for Navigation},
    booktitle = {Proceedings of the IEEE/CVF Conference on Computer Vision and Pattern Recognition (CVPR)},
    month     = {June},
    year      = {2021},
    pages     = {1643--1653}
}

@inproceedings{hamt,
 author = {Chen, Shizhe and Guhur, Pierre-Louis and Schmid, Cordelia and Laptev, Ivan},
 booktitle = {Advances in Neural Information Processing Systems},
 editor = {M. Ranzato and A. Beygelzimer and Y. Dauphin and P.S. Liang and J. Wortman Vaughan},
 pages = {5834--5847},
 publisher = {Curran Associates, Inc.},
 title = {History Aware Multimodal Transformer for Vision-and-Language Navigation},
 url = {https://proceedings.neurips.cc/paper_files/paper/2021/file/2e5c2cb8d13e8fba78d95211440ba326-Paper.pdf},
 volume = {34},
 year = {2021}
}

@misc{beyondwaypoints,
  title         = {{Beyond Waypoints}: A Trajectory-Centric Waypointing Paradigm
                   for {Vision-Language Navigation}},
  author        = {Shi, Haoxiang and Deng, Xiang and Zhang, Haoyu and
                   Chu, Qiaohui and Wang, Yaowei and Nie, Liqiang},
  year          = {2026},
  eprint        = {2606.07244},
  archivePrefix = {arXiv},
  primaryClass  = {cs.RO},
  doi           = {10.48550/arXiv.2606.07244},
  url           = {https://arxiv.org/abs/2606.07244},
  howpublished={arXiv preprint arXiv:2606.07244}
}

@inproceedings{instructnav,
  title     = {{InstructNav}: Zero-shot System for Generic Instruction
               Navigation in Unexplored Environment},
  author    = {Long, Yuxing and Cai, Wenzhe and Wang, Hongcheng
               and Zhan, Guanqi and Dong, Hao},
  booktitle = {Proceedings of The 8th Conference on Robot Learning},
  pages     = {2049--2060},
  year      = {2025},
  editor    = {Agrawal, Pulkit and Kroemer, Oliver and Burgard, Wolfram},
  volume    = {270},
  series    = {Proceedings of Machine Learning Research},
  publisher = {PMLR}
}

@article{canav,
  title   = {Constraint-Aware Zero-Shot Vision-Language Navigation
             in Continuous Environments},
  author  = {Chen, Kehan and An, Dong and Huang, Yan and Xu, Rongtao
             and Su, Yifei and Ling, Yonggen and Reid, Ian
             and Wang, Liang},
  journal = {IEEE Transactions on Pattern Analysis and Machine Intelligence},
  volume  = {47},
  number  = {11},
  pages   = {10441--10456},
  year    = {2025},
  doi     = {10.1109/TPAMI.2025.3594204}
}

@inproceedings{navmorph,
  title     = {{NavMorph}: A Self-Evolving World Model
               for Vision-and-Language Navigation
               in Continuous Environments},
  author    = {Yao, Xuan and Gao, Junyu and Xu, Changsheng},
  booktitle = {Proceedings of the IEEE/CVF International Conference
               on Computer Vision (ICCV)},
  pages     = {5536--5546},
  month     = {October},
  year      = {2025},
  doi       = {10.1109/ICCV51701.2025.00525}
}

@inproceedings{sc2wm,
  title     = {{$SC^2$-WM}: A Self-Correcting World Model
               with Closed-Loop Feedback for Vision-and-Language
               Navigation in Continuous Environments},
  author    = {Yao, Xuan and Zhu, Yuze and Gao, Junyu
               and Wang, Zongmeng and Xu, Changsheng},
  booktitle = {Proceedings of the 43rd International Conference
               on Machine Learning (ICML)},
  year      = {2026}
}

@inproceedings{envdrop,
  title     = {Learning to Navigate Unseen Environments:
               Back Translation with Environmental Dropout},
  author    = {Tan, Hao and Yu, Licheng and Bansal, Mohit},
  booktitle = {Proceedings of the 2019 Conference of the North American
               Chapter of the Association for Computational Linguistics:
               Human Language Technologies, Volume 1 (Long and Short Papers)},
  pages     = {2610--2621},
  year      = {2019},
  address   = {Minneapolis, Minnesota},
  publisher = {Association for Computational Linguistics},
  doi       = {10.18653/v1/N19-1268},
  month={June}
}

@inproceedings{matterport3d,
  title     = {{Matterport3D}: Learning from {RGB-D} Data in Indoor Environments},
  author    = {Chang, Angel and Dai, Angela and Funkhouser, Thomas
               and Halber, Maciej and Niessner, Matthias
               and Savva, Manolis and Song, Shuran
               and Zeng, Andy and Zhang, Yinda},
  booktitle = {2017 International Conference on 3D Vision (3DV)},
  pages     = {667--676},
  year      = {2017},
  doi       = {10.1109/3DV.2017.00081}
}

@inproceedings{habitat,
  title     = {Habitat: A Platform for Embodied AI Research},
  author    = {Savva, Manolis and Kadian, Abhishek and Maksymets, Oleksandr
               and Zhao, Yili and Wijmans, Erik and Jain, Bhavana
               and Straub, Julian and Liu, Jia and Koltun, Vladlen
               and Malik, Jitendra and Parikh, Devi and Batra, Dhruv},
  booktitle = {Proceedings of the IEEE/CVF International Conference
               on Computer Vision (ICCV)},
  pages     = {9339--9347},
  year      = {2019},
  doi       = {10.1109/ICCV.2019.00943}
}

@article{anderson2018evaluation,
  title   = {On Evaluation of Embodied Navigation Agents},
  author  = {Anderson, Peter and Chang, Angel X. and Chaplot, Devendra
             Singh and Dosovitskiy, Alexey and Gupta, Saurabh and
             Koltun, Vladlen and Kosecka, Jana and Malik, Jitendra and
             Mottaghi, Roozbeh and Savva, Manolis and Zamir, Amir R.},
  journal = {arXiv preprint arXiv:1807.06757},
  year    = {2018},
  url     = {https://arxiv.org/abs/1807.06757}
}

@inproceedings{ndtw,
  title     = {General Evaluation for Instruction Conditioned Navigation
               Using Dynamic Time Warping},
  author    = {Ilharco, Gabriel and Jain, Vihan and Ku, Alexander and
               Ie, Eugene and Baldridge, Jason},
  booktitle = {NeurIPS 2019 Workshop on Visually Grounded Interaction
               and Language},
  year      = {2019},
  url       = {https://arxiv.org/abs/1907.05446}
}

@InProceedings{evonav,
    author = {Dai, Guangzhao and Wang, Shuo and Wang, Zihan and Xie, Guo-Sen and Yang, Yang and Pan, Jinshan and Sun, Qianru and Shu, Xiangbo},
    title = {History to Future: Evolving Agent with Experience and Thought for Zero-shot Vision-and-Language Navigation},
    booktitle = {Proceedings of the IEEE/CVF Conference on Computer Vision and Pattern Recognition (CVPR)},
    month = {June},
    year = {2026},
    pages = {15177-15187}
}
\bibliographystyle{plainnat}

\appendix

\section{Implementation details.}
\label{app:implementation}
We adopt Qwen3-VL-8B-Instruct~\citep{qwen3vl} as the backbone. The model is
trained for one epoch with the vision encoder frozen, while the
vision--language projection modules and the language model are fine-tuned.
Table~\ref{tab:implementation} summarizes the shared training and inference
settings. We optimize the standard autoregressive cross-entropy loss over
the assistant action responses.

We present the prompt format used by Canvas-VLN. At every policy call,
the prompt is reconstructed using the updated GETM, recent turns, and
current observations; previous assistant outputs are not retained as
conversation history.

\begin{rolloutbox}
\textbf{System:}
\emph{You are a visual navigation policy. Follow the instruction using
past executed trajectory memory, recent turns if provided, and the
current horizontal RGB and trajectory canvas. Predict the next action.}

\par\smallskip
\textbf{User:}
\emph{Navigation instruction: \promptslot{instruction}}\\[2pt]
\emph{Past start observation:}\ \promptslot{GETM\_1}\\[2pt]
\emph{Past yaw transition after segment 1:
turned left about 90 degrees.}\\[2pt]
\emph{Past executed memory segment 2:}\ \promptslot{GETM\_2}\\[2pt]
\emph{Recent executed turns since last translation:
R15, L15, R15 (net R15).}\\[2pt]
\emph{Current horizontal RGB view (semantic context):}\
\promptslot{horizontal\_RGB}\\[2pt]
\emph{Current trajectory canvas (coordinate frame):}\
\promptslot{trajectory\_canvas}\\[2pt]
\emph{Return exactly one of:}
\texttt{[(u1,v1),(u2,v2),...]}
\emph{for a forward trajectory on the current trajectory canvas;}
\texttt{TURN\_LEFT}~\(k\)
\emph{or}
\texttt{TURN\_RIGHT}~\(k\)
\emph{for \(k\) consecutive \(15^\circ\) rotations; or}
\texttt{STOP}.
\emph{Never predict coordinates on the horizontal RGB view.}

\par\smallskip
\textbf{Assistant:}
\texttt{[(384,449),(370,335),(373,267),(375,223)]}

\begin{center}
  \rule{0.85\linewidth}{0.4pt}
\end{center}
\textbf{Next call:}
\promptslot{instruction},
\promptslot{updated\_GETM},
\promptslot{new\_horizontal\_RGB},
\promptslot{new\_canvas}. \\[2pt]
\quad
\textbf{Assistant:}\ \texttt{STOP}
\end{rolloutbox}

\begin{table}[htbp]
\setlength{\belowcaptionskip}{\baselineskip}
\caption{Shared model, training, and inference settings for the evaluated configuration.}
\label{tab:implementation}
\centering
\begin{tabular}{ll}
\toprule
Setting & Value \\
\midrule
Backbone & Qwen3-VL-8B-Instruct \\
Training epochs / seed & 1 / 42 \\
Global batch size & 128 \\
Learning rate / schedule & $2\times10^{-5}$ / cosine \\
Warmup ratio / weight decay & 0.03 / 0 \\
Configured tokenizer context length & 8,192 tokens \\
Training precision / sharding & BF16 / ZeRO-3 \\
Current RGB views & $0^\circ$ and $35^\circ$ downward pitch \\
RGB resolution / horizontal field of view & $640\times480$ / $90^\circ$ \\
Current trajectory canvas & $768\times512$ \\
Historical canvases (including populated active) & At most 8 \\
Executed positions per historical canvas & At most 8 \\
Predicted points per future trajectory & At most 8 \\
Executed-position sampling interval & 0.5\,m \\
Same-direction turn threshold & $75^\circ$ \\
Visibility margin / depth tolerance & 8 pixels / 0.35\,m \\
Short-horizon turn records & At most 6, reset by translation \\
Greedy decoding maximum new tokens & 128 \\
Action limit / success threshold & 500 / strictly below 3\,m after STOP \\
\bottomrule
\end{tabular}
\end{table}

The historical canvases retain the RGB image plane of their anchor observations. The current prediction canvas embeds its $640\times480$ RGB image with a 64-pixel horizontal offset inside a $768\times512$ canvas; predicted coordinates refer to that current canvas.

\section{Forward execution budget}
\label{app:forward_budget}
The forward budget $B$ controls how many forward actions can be executed from a trajectory prediction before the next policy call using updated observations. We compare $B\in\{2,4,6\}$, corresponding to nominal forward-execution budgets of $0.5$, $1.0$, and $1.5$\,m per prediction. Table~\ref{tab:forward_budget} pairs SR and SPL with mean policy calls on the same population in each column group. 

For RxR, following Route2Step~\citep{route2step}, we additionally report a fixed current-navmesh reachable subset of \RxrReachN{} episodes. The other 99 episodes correspond to 33 routes with three English instructions each; their start and goal lie in disconnected components of the installed navigation mesh. The same exclusion set is applied to all execution budgets after evaluating the full split. 

The two-forward-action setting has the highest success rate on both datasets among the three evaluated budgets. Moving from $B=4$ to $B=2$ increases SR by \RtwoBudgetGain{} percentage points on R2R and \RxrBudgetGain{} points on the RxR reachable subset, with more frequent policy calls. Increasing the budget from four to six further reduces call counts, while SR remains close to the four-action setting.

\begin{table}[tbp]
\setlength{\belowcaptionskip}{\baselineskip}
\caption{Matched execution-horizon analysis with fixed model weights, memory construction, controller, and episode sets. Calls are actual policy invocations per episode. RxR columns both use the same 3,570-episode current-navmesh reachable subset.}
\label{tab:forward_budget}
\begin{center}
\begin{tabular}{l|rrr|rrr}
\toprule
\multirow{2}{*}{$B$}
 & \multicolumn{3}{c|}{R2R-CE ($N=1{,}839$)} & \multicolumn{3}{c}{RxR-CE ($N=3{,}570$)} \\
\cmidrule{2-3}\cmidrule{4-7}
& \textbf{SR$\uparrow$}& \textbf{SPL$\uparrow$} & \textbf{Calls} & \textbf{SR$\uparrow$}& \textbf{SPL$\uparrow$} & \textbf{Calls} \\
\midrule
2 & 53.83 & 48.03 & 37.05 & 62.24 & 51.15 & 59.93 \\
4 & 50.68 & 43.96 & 20.63 & 56.61 & 45.75 & 32.93 \\
6 & 50.73 & 43.79 & 15.50 & 56.33 & 45.31 & 23.66 \\
\bottomrule
\end{tabular}
\end{center}
\end{table}

\section{Statistical analysis}
\paragraph{Navigation horizons.}
\label{app:navigation_horizons}
We further analyze the effect of navigation horizon on the reachable
RxR-CE Val-Unseen episodes. Episodes are divided into four
equal-sized groups according to reference-path length, with Q1
containing the shortest routes and Q4 the longest. We report paired
GETM minus Raw-Anchor differences because both variants are evaluated
on the same episode set. 

GETM produces positive point estimates in three of the four groups. In
Q1, it improves SR and SPL by 2.24 and 2.03 percentage points,
respectively, although both confidence intervals cross zero. Q2 shows
small negative differences of $-1.23$ points in SR and $-0.47$ points
in SPL, again with intervals spanning zero. The clearest improvement
occurs in Q3, where GETM increases SR by 4.26 points
($95\%$ CI: $[0.34, 8.08]$) and SPL by 3.38 points
($95\%$ CI: $[0.45, 6.42]$).

In Q4, the point estimates remain positive, at $+1.34$ points in SR
and $+1.21$ points in SPL, but their confidence intervals,
$[-2.68, 5.37]$ and $[-2.08, 4.49]$, cross zero. These results should
therefore be interpreted as an uncertain positive trend rather than
conclusive evidence of improvement on the longest routes. Nevertheless,
when Q3 and Q4 are aggregated, GETM improves SR and SPL by 2.80 and
2.29 points, respectively, suggesting that its overall advantage is
stronger in the longer half of the evaluation set.

Our failure analysis suggests two factors behind the gain reduction
from Q3 to Q4. First, GETM retains at most eight anchor images under a
fixed FIFO memory budget. As an episode becomes increasingly long,
earlier trajectory segments are evicted, and the retained memory covers
a smaller fraction of the complete navigation history. The benefit of
explicit execution history therefore begins to saturate once the route
length exceeds the effective memory horizon. Second, GETM records the
trajectory actually executed by the agent rather than an oracle
trajectory. Consequently, navigation, localization, or projection
errors can also be written into memory. Longer episodes provide more
opportunities for such errors to accumulate, making some stored
segments less informative or potentially misleading for subsequent
decisions. Together, bounded memory coverage and accumulated erroneous
history provide a plausible explanation for the smaller and less
certain gains observed in Q4.

\begin{figure}[!htbp]
    \centering
    \includegraphics[width=\linewidth,height=.79\textheight,keepaspectratio]{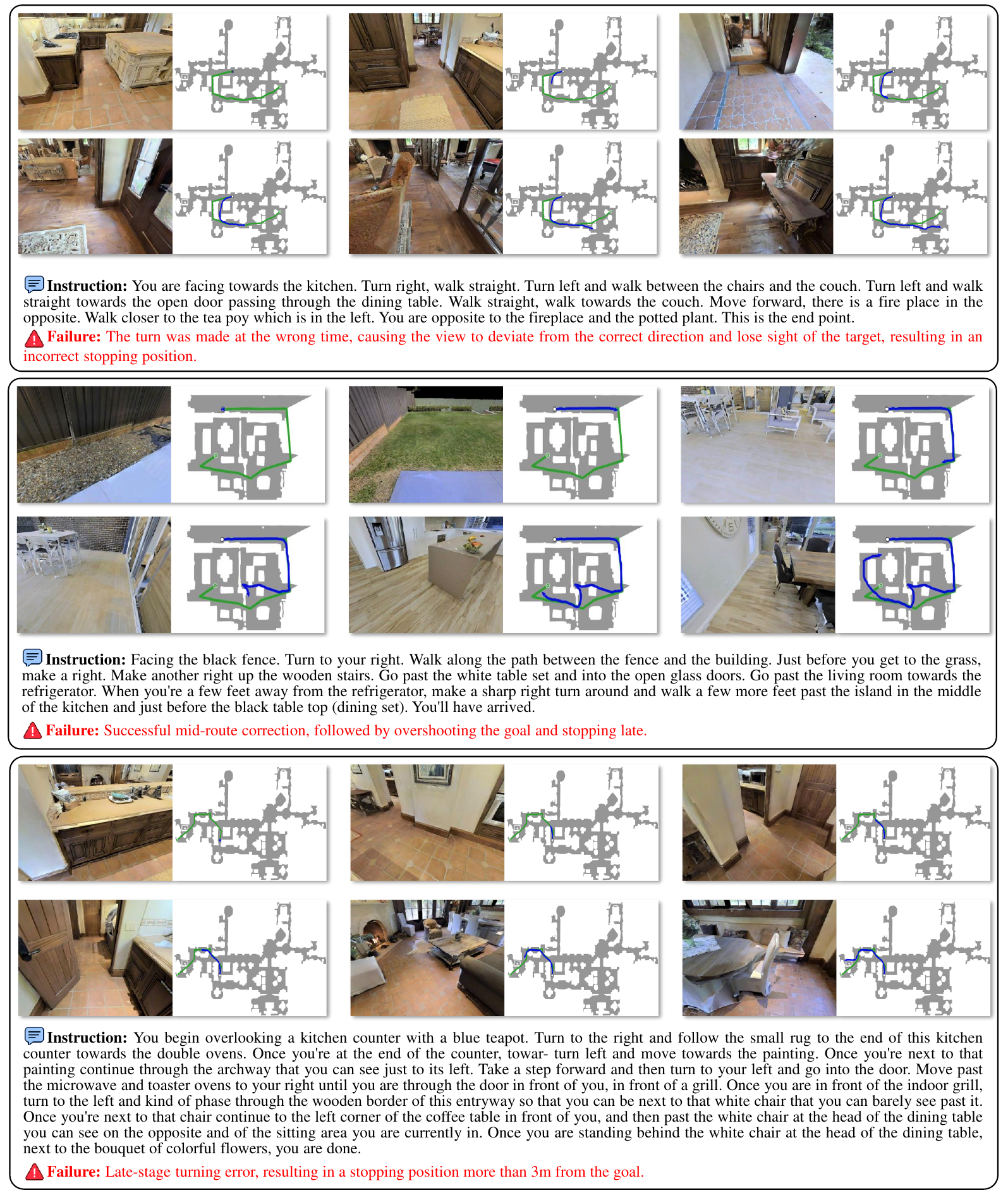}
    \caption{Visualization and presentation of the types of failure cases.}
    \label{fig:RxR_failure}
\end{figure}

\paragraph{Failure case analysis.}
Our qualitative analysis on RxR-CE identifies two representative failure
modes in Figure~\ref{fig:RxR_failure}. In the top example, the agent
makes an incorrect turn midway through the episode but recovers at the next
intersection, suggesting that GETM provides useful history for self-correction.
However, another turning error near the end causes the agent to pass the
intended stopping region and stop late. This behavior may be amplified by
the multi-step \texttt{TURN}-$k$ protocol, which executes $k$ consecutive
$15^\circ$ rotations from a single prediction; an error in either turn
timing or $k$ can therefore produce a substantial heading deviation before
the policy is queried again. In the bottom example, the agent closely follows
the expert path throughout most of the episode, but fails to execute the final
turn and determine the correct stopping point. This indicates that successful
long-horizon route following does not necessarily translate into reliable
fine-grained control near the goal. Moreover, because Canvas-VLN is trained
on expert demonstrations without DAgger-style on-policy data, it receives
limited supervision for recovering from its own turning errors and handling
perturbed near-goal states. These cases motivate more frequent observation
updates during multi-step turns and targeted on-policy training for recovery
and stopping decisions.

\section{More real-world results}
\label{app:more_realrobot_results}
\begin{figure}[t]
    \centering
    \includegraphics[width=\linewidth,height=.84\textheight,keepaspectratio]{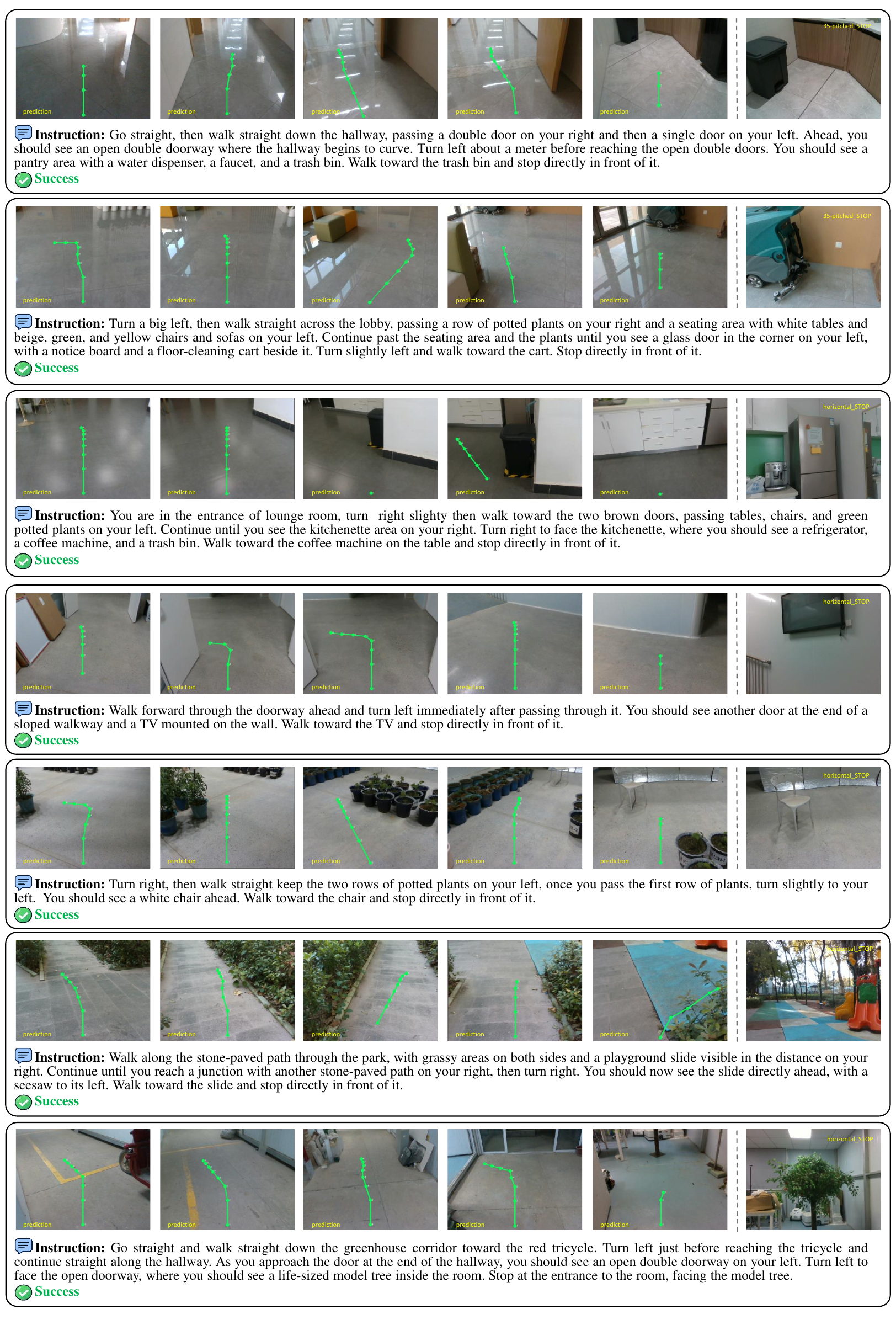}
    \caption{Additional successful real-world navigation examples.}
    \label{fig:realrobot_success}
\end{figure}

\begin{figure}[t]
    \centering
    \includegraphics[width=\linewidth,height=.84\textheight,keepaspectratio]{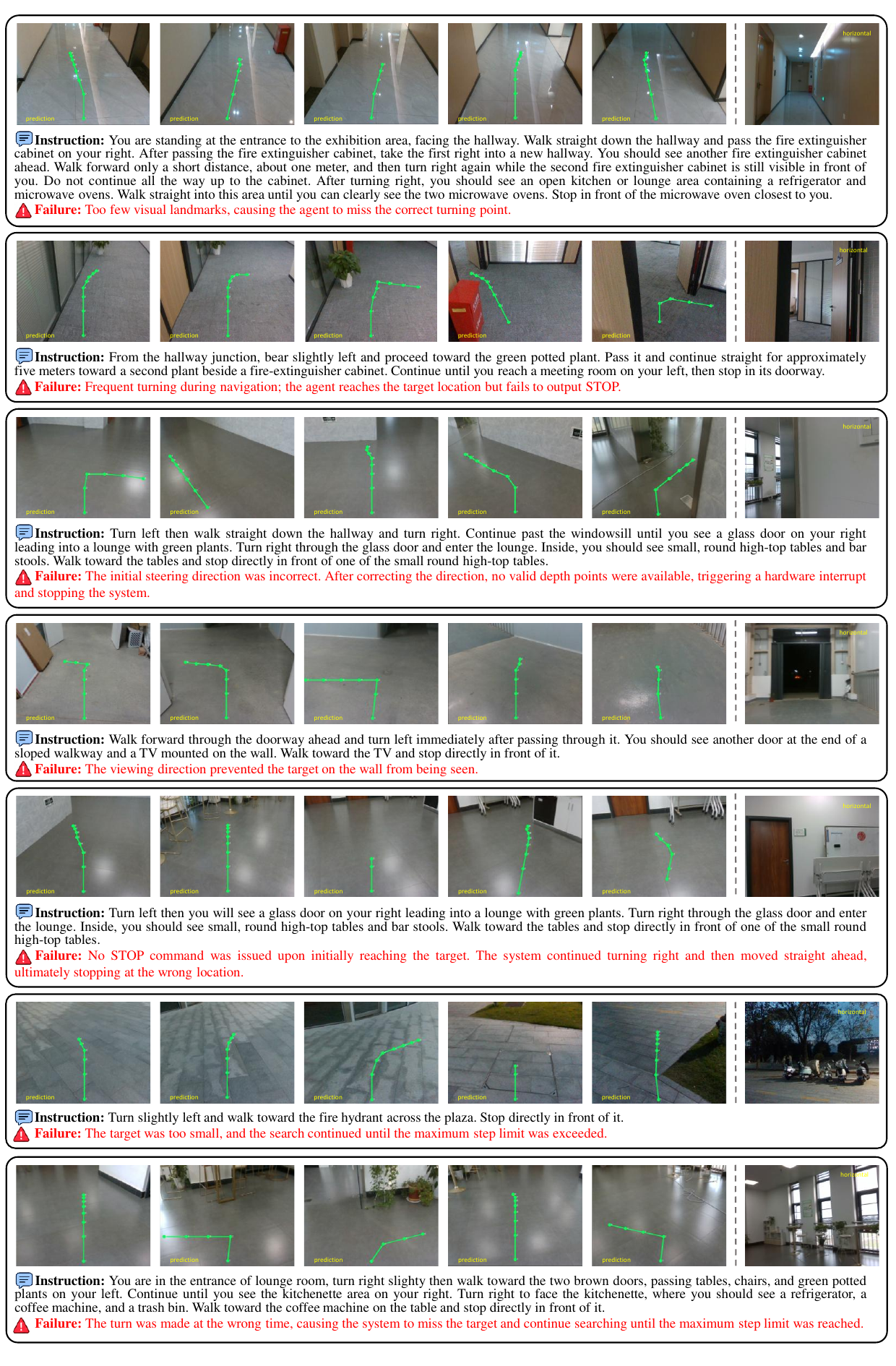}
    \caption{Real-world navigation failure cases.}
    \label{fig:realrobot_failure}
\end{figure}

Figure~\ref{fig:realrobot_success} and ~\ref{fig:realrobot_failure} presents 
additional real-world results. On long routes with sparse
visual landmarks, Canvas-VLN occasionally misses the instructed turning
point and continues forward. Even when the turn is executed, variations in
the resulting camera heading may prevent the agent from observing a kitchen
or pantry that becomes visible only after two closely spaced $90^\circ$
turns. We attribute these failures to the high visual similarity among GETM
segments in landmark-sparse corridors, which makes the relevant location
difficult to distinguish, together with sensitivity to post-turn viewpoints
that can obscure narrow doors and entrances. In other cases, the agent
reaches the target but fails to output \texttt{STOP}, likely because the
final viewpoint does not reveal sufficient semantic evidence of the
specified room and target.

Wheel angular velocities reported by the chassis are converted to wheel odometry by \nolinkurl{diff_drive_controller}. An EKF in \nolinkurl{robot_localization} fuses planar 
linear velocity from wheel odometry with yaw angular velocity from a Hipnuc IMU. The 
resulting local pose is published as \texttt{/odom} and used to update GETM. The filter 
uses neither IMU absolute orientation nor acceleration, and no additional localization 
source is used. Camera poses are computed by composing the estimated base pose with 
calibrated camera extrinsics.

\section{Pixel-trajectory execution in habitat}
\label{app:controller}

Canvas-VLN predicts an ordered sequence of waypoints on the trajectory
canvas, whereas Habitat accepts only discrete navigation actions. We
therefore use a simulator-specific controller to translate pixel
trajectories into executable actions. Each predicted waypoint is first
mapped to the RGB image plane and back-projected into 3D using the current
depth observation, camera intrinsics, and camera pose. If the corresponding
depth value is invalid, the controller searches progressively larger local
windows ($3\times3$, $5\times5$, and $7\times7$) and selects a valid pixel
whose depth is closest to the local median; waypoints without valid depth
are discarded.

The resulting 3D waypoints are validated sequentially against Habitat's
navigation mesh. A non-navigable waypoint is first snapped to the mesh and
is rejected if snapping fails, the displacement exceeds $0.5$\,m, or its
vertical component exceeds $0.35$\,m. Let $d_E$ and $d_G$ denote the
Euclidean and geodesic distances, respectively, from the current validation
anchor to the candidate waypoint. We additionally reject the waypoint if
it is unreachable or if
\[
    d_G > 2d_E + 0.5\,\mathrm{m},
\]
which filters projections that lie across walls or require excessive
detours. Each accepted waypoint becomes the anchor for validating the next
one. The validated sequence is executed using Habitat's navmesh-aware
\texttt{ShortestPathFollower} with a $0.25$\,m goal radius. Execution is
terminated after the prescribed forward-action budget, after which the
policy is queried again with updated observations. If a prediction cannot
be parsed, projected, or safely validated, the policy receives brief
execution feedback and is allowed one immediate re-prediction.

The navigation mesh is accessed exclusively by the downstream controller
and is never exposed to the VLM. In particular, the policy receives no
goal coordinates, reference trajectory, distance-to-goal signal, or
navigation-mesh representation. The controller and all of its parameters
are held fixed across GETM, Raw Anchor, and the other ablation
variants.

Navmesh validation and \texttt{ShortestPathFollower} are specific to the
Habitat evaluation protocol and are not components of the learned policy
or GETM. In physical deployment, they are replaced by back-projection from
onboard RGB-D observations and the robot's local motion-planning and
control stack. Developing a fully onboard obstacle-aware controller is
outside the scope of this work, which focuses on long-horizon trajectory
memory and multimodal navigation policy learning.

\section{Robustness to geometric errors}
\label{app:robustness}

\begin{figure}[!htbp]
    \centering
    \includegraphics[width=\linewidth]{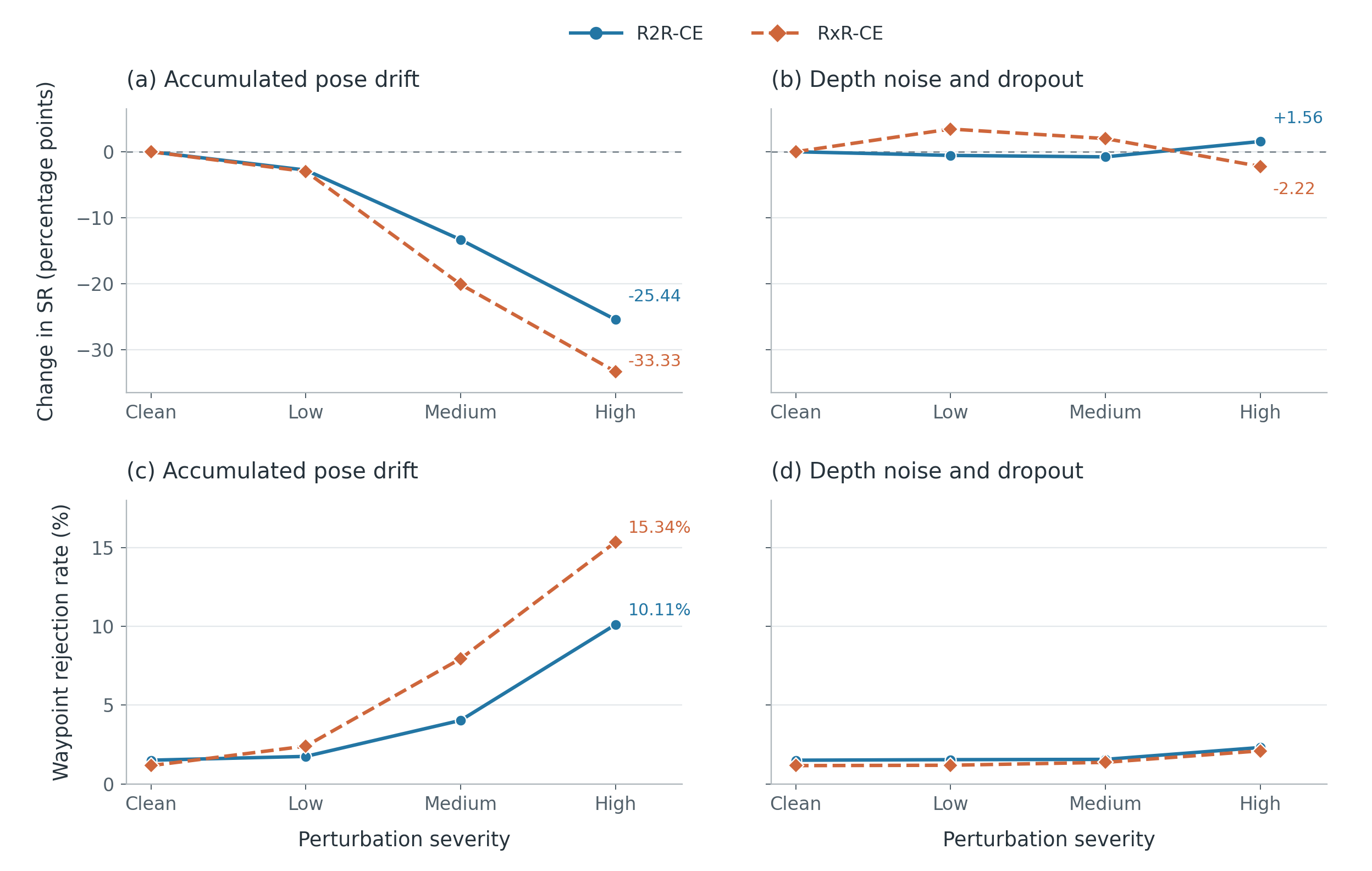}
    \caption{\textbf{Sensitivity to accumulated pose drift and depth corruption.}
Panels (a–b) show SR changes relative to clean performance (R2R-CE: 54.67\%; RxR-CE: 58.00\%); panels (c–d) show the fraction of projected waypoints rejected by local executability validation. Perturbed conditions are averaged over three noise seeds. Clean is evaluated once, and pose and depth are perturbed separately.}
    \label{fig:geometric_sensiticity}
\end{figure}

We evaluate sensitivity to geometric estimation errors using a fixed checkpoint, unchanged controller, and matched 300-episode val-unseen subsets of R2R-CE and RxR-CE. Pose and depth perturbations are evaluated independently at three severity levels. For pose drift, the low/medium/high settings jointly specify translation drift of 1/3/5\% of traveled distance, yaw drift of \(0.25^\circ/0.75^\circ/1.50^\circ\) per traveled meter, and additional yaw drift of 0.5/1/2\% of absolute executed rotation. Drift direction and yaw sign are sampled once per episode, with errors accumulating throughout execution. For depth corruption, the relative Gaussian noise standard deviation and pixel dropout probability are jointly set to 1/5/10\%. Each perturbed condition is averaged over three noise seeds, and navigation metrics are computed using simulator ground truth.

Figure~\ref{fig:geometric_sensiticity} shows that accumulated pose drift causes progressively larger performance degradation. Under low drift, SR decreases by 2.78/3.00 percentage points on R2R-CE/RxR-CE; under high drift, these decreases reach 25.44/33.33 points. Concurrently, waypoint rejection rises from 1.50\%/1.16\% to 10.11\%/15.34\%. This trend is consistent with deteriorating geometric consistency in the combined memory, projection, and execution pipeline. In contrast, the tested independent pixel-wise depth corruption has a smaller effect: low and medium corruption produce no consistent SR decrease, while high corruption changes SR by \(+1.56/-2.22\) points on R2R-CE/RxR-CE. Overall, these results identify accumulated pose drift as the more consequential source of degradation under the tested protocol. 

\end{document}